%% file: main.tex
\documentclass[sigconf,nonacm]{acmart}
\usepackage{booktabs}
\input{tables/style}
\graphicspath{{figures/}}
\setcopyright{none}
\acmConference[KDD '27]{the 33rd ACM SIGKDD Conference on Knowledge Discovery and Data Mining}{August 1--5, 2027}{San Jose, CA, USA}
\acmYear{2027}
\copyrightyear{2027}
\acmDOI{}
\acmISBN{}
\authorsaddresses{}
\newcommand{\celeg}{\emph{C.~elegans}}
\newcommand{\ecoli}{\emph{E.~coli}}
\newcommand{\mz}{\ensuremath{m/z}}
\begin{document}
\title[REPLICA for De Novo Peptide Sequencing]{\texorpdfstring{\makebox[\linewidth][l]{\includegraphics[height=0.36in,keepaspectratio]{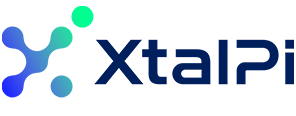}\hspace{0.20in}\includegraphics[height=0.36in,keepaspectratio]{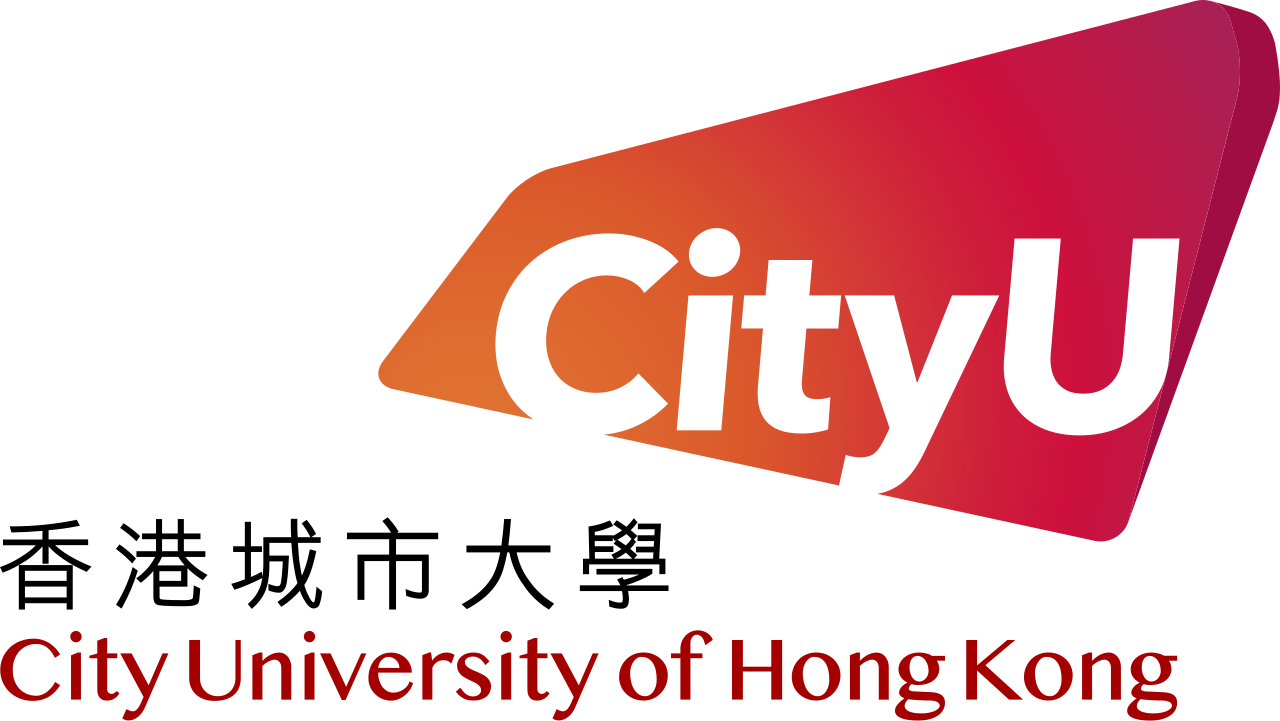}}\\[0.25em]}{}REPLICA: Synthetic Spectra for Data-Efficient De~Novo~Peptide~Sequencing}
\author{Zhi Song}
\authornote{Corresponding author: Zhi Song.}
\affiliation{\institution{XtalPi \& CityU HK}\city{Hong Kong}\country{China}}
\author{Zejian Ding}
\affiliation{\institution{CityU HK}\city{Hong Kong}\country{China}}
\author{Zidong Thomas Su}
\affiliation{\institution{XtalPi \& Tsinghua}\city{Beijing}\country{China}}
\author{Samith Va}
\affiliation{\institution{XtalPi \& Tsinghua}\city{Beijing}\country{China}}
\author{Kunyi Li}
\affiliation{\institution{CityU HK}\city{Hong Kong}\country{China}}
\author{Xuan Yu}
\affiliation{\institution{CityU HK}\city{Hong Kong}\country{China}}
\author{Tongfu E}
\affiliation{\institution{XtalPi}\city{Shenzhen}\country{China}}
\author{Jingyi Pang}
\affiliation{\institution{XtalPi}\city{Shenzhen}\country{China}}
\author{Jin Ma}
\affiliation{\institution{XtalPi}\city{Shenzhen}\country{China}}
\author{Minhao Huang}
\affiliation{\institution{XtalPi}\city{Shenzhen}\country{China}}
\author{Lusheng Wang}
\authornote{Corresponding author: Lusheng Wang.}
\affiliation{\institution{CityU HK}\city{Hong Kong}\country{China}}
\makeatletter
\def\@mkauthorsaddresses{}
\makeatother
\renewcommand{\shortauthors}{Song et al.}
\begin{abstract}
Deep models for \emph{de novo} peptide sequencing require large collections of labeled tandem mass spectra, yet new instruments, proteases, and low-input protocols rarely provide enough labeled measurements for effective training. Protein databases offer millions of candidate sequences, while standard spectrum predictors output a single deterministic intensity pattern per peptide and omit the peak dropout and intensity fluctuations observed across repeated acquisitions. We present REPLICA, a two-stage generator that separates sequence-conditioned fragment intensity prediction from an intensity-conditioned stochastic observation model fitted to repeated measurements. An angular distance decomposition shows why close agreement with single measurements can still conceal missing repeat-to-repeat variation, and guides dispersion and discrepancy calibration. Across 14 held-out Orbitrap and timsTOF benchmarks, REPLICA achieves the highest median spectral angle and Pearson correlation in every comparison, and raises full-spectrum cosine similarity on yeast from 0.380 to 0.555. On complete, label-independent MGF scans, fine-tuning Casanovo with 1,000 measured \celeg{} inputs and disjoint synthetic spectra from any of four source proteomes raises mean full-peptide recall by 9.19--10.17 percentage points across three seeds using a reusable human HeLa profile. With 100 measured inputs, recall rises from 22.59\% to 34.27\%, exceeding count-matched measurement replay by 8.58 points. A ten-seed ablation confirms that stochastic rendering improves recall and residue precision beyond deterministic predictions; under frozen predictors with matched calibration budgets, REPLICA leads external generators by 0.15--0.44 points across six test settings and wins all five paired seeds on pooled target panels, while adapting REPLICA on the sequencer's target training scans and scaling to 186,880 shared candidates yields 5.83 and 6.03 point leads over static external predictors. Alongside downstream gains in database rescoring, candidate reranking, and modification ranking, we release a quality-controlled 5.08-million-spectrum human and PTM synthetic atlas and a 432,000-spectrum plug-and-play generator benchmark.
\end{abstract}
\maketitle
\input{sections/introduction}
\input{sections/generator}
\input{sections/fidelity}

\input{sections/utility}
\input{sections/discussion}
\label{end:paper}
\bibliographystyle{ACM-Reference-Format}
\bibliography{references}
\appendix
\input{sections/appendix}
\end{document}

%% file: tables/style.tex
\definecolor{RepBlue}{HTML}{223F5A}
\definecolor{ProBlue}{HTML}{8297A5}
\definecolor{APDClay}{HTML}{99968E}
\definecolor{MSPTeal}{HTML}{597B80}
\definecolor{RefGray}{HTML}{B2BBC1}
\definecolor{TabInk}{HTML}{253748}
\definecolor{TabProsit}{HTML}{415F72}
\definecolor{TabAPD}{HTML}{615E57}
\definecolor{TabMS}{HTML}{405F63}
\definecolor{TabRef}{HTML}{42535E}
\colorlet{TabHead}{RepBlue!13}
\colorlet{TabStripe}{ProBlue!5}
\colorlet{TabGroup}{MSPTeal!11}
\colorlet{TabFocus}{RepBlue!9}
\colorlet{TabBase}{RefGray!10}
\makeatletter
\newcommand{\RepBand}[1]{\noalign{%
  \begingroup\color{#1}%
  \hrule width\linewidth height\dimexpr\ht\@arstrutbox+\dp\@arstrutbox\relax
  \kern-\dimexpr\ht\@arstrutbox+\dp\@arstrutbox\relax
  \endgroup}}
\makeatother
\newcommand{\RepTop}{\noalign{\begingroup\color{RepBlue}\hrule height\heavyrulewidth\endgroup}}
\newcommand{\RepBottom}{\noalign{\begingroup\color{RepBlue}\hrule height\heavyrulewidth\endgroup}}
\newcommand{\RepLine}{\noalign{\begingroup\color{RepBlue!48}\hrule height\lightrulewidth\endgroup}}
\newcommand{\RepHead}[1]{\textcolor{TabInk}{\textbf{#1}}}
\newcommand{\RepValue}[1]{\textcolor{RepBlue}{\textbf{#1}}}
\newcommand{\RepPos}[1]{\textcolor{TabMS}{#1}}
\newcommand{\RepNeg}[1]{\textcolor{TabAPD}{#1}}
\newcommand{\RepName}[2]{\textcolor{#1}{\textbf{#2}}}
\newcommand{\RepTable}{\renewcommand{\arraystretch}{1.14}}

%% file: sections/introduction.tex
\section{Introduction}

In tandem mass spectrometry (MS/MS) proteomics, a \emph{de novo} peptide sequencer reconstructs an entire amino-acid sequence directly from a noisy list of fragment mass-to-charge (\mz{}) peaks and intensities~\cite{deepnovo,casanovo,instanovo,prime}. Current neural sequencers perform well when trained on millions of labeled spectra~\cite{casanovo,massnet}, but labeled spectra are scarce whenever a laboratory adopts a different mass analyzer such as dual-TIMS time-of-flight (timsTOF), a non-tryptic digestion enzyme, or a low-input protocol. Repeating a small set of target measurements during fine-tuning quickly overfits the decoder to observed peptides, whereas unadapted models lose accuracy under acquisition shift~\cite{casanovo}.

Sequence databases such as UniProt already provide hundreds of millions of unlabeled peptide sequences~\cite{uniprot}. Turning those sequences into effective training spectra requires modeling both how a peptide fragments and which fragments an instrument records in a single scan. Existing sequence-to-spectrum predictors---Prosit~\cite{prosit}, MS2PIP~\cite{ms2pip}, and AlphaPeptDeep~\cite{apd}---output one deterministic intensity pattern per peptide, omitting scan-to-scan variability. Across repeated scans of the same precursor ion (such as \texttt{AAANLKPTLEIK}$^{2+}$, Appendix~\ref{app:point}), prominent backbone fragments persist while weaker ions drop out intermittently, surviving intensities fluctuate, heavy isotopes split peaks, and background ions intrude. Because neighboring fragment peaks define residue mass steps along the backbone, losing one weak peak erases two adjacent mass differences and drives correlated errors across sequencers~\cite{ambig}. Deterministic templates never expose a decoder to this missing-peak ambiguity.

On a \celeg{} timsTOF split of complete, unannotated MGF scans where 64 of 100 measured training inputs pass label-blind quality filters, fine-tuning Casanovo~\cite{casanovo} on those measurements alone recovers 1,880 of 8,324 accepted test peptides (22.59\%), and replaying the 64 scans to 65,424 training rows reaches 2,139 (25.70\%). Filling the same training budget with stochastic REPLICA spectra synthesized from \emph{Drosophila} peptides---using a reusable human HeLa profile and sharing zero backbones with any measured split---recovers 2,853 peptides (34.27\%), adding 714 full sequences over replay and 973 over measured-only training (Table~\ref{tab:mainresult}).

\begin{figure*}[t]
\centering
\includegraphics[width=\textwidth]{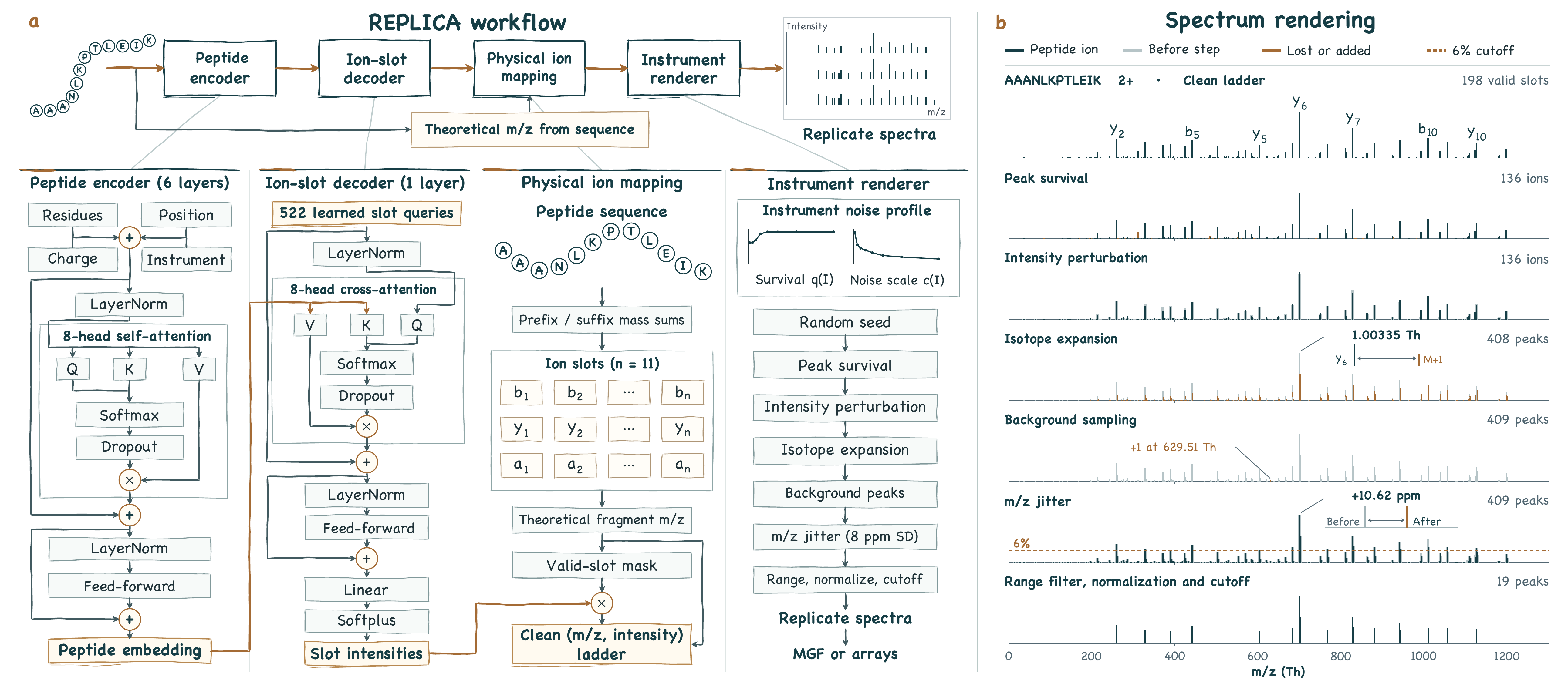}
\caption{REPLICA spectrum generation. (a) Six pre-norm Transformer layers encode residue, position, precursor charge, and instrument embeddings; 522 learned ion-slot queries cross-attend to the peptide memory while prefix and suffix residue masses assign exact \mz{} values to valid fragment slots (198 valid for \texttt{AAANLKPTLEIK}$^{2+}$). (b) A stochastic renderer fitted on repeated measurements samples intensity-dependent peak survival, log-normal intensity variation, averagine isotope envelopes, Poisson background peaks, mass jitter, and dynamic-range thresholding.}
\Description{Two-stage REPLICA architecture combining a six-layer Transformer encoder and cross-attentive ion-slot decoder with exact fragment mass calculation and a stochastic instrument renderer.}
\label{fig:generator}
\end{figure*}

\paragraph{Contributions.}
We demonstrate that physics-constrained, measurement-calibrated stochastic forward modeling improves data-efficient inverse sequence learning and contribute open community resources:
\begin{enumerate}
\item \textbf{Physics-constrained, measurement-calibrated generation.} REPLICA pairs analytical fragment-mass calculation and adaptable cross-attentive intensity prediction with an intensity-conditioned stochastic renderer fitted to repeated scans (Section~\ref{sec:gen}).
\item \textbf{Dispersion decomposition and calibration.} We decompose angular distance into repeat dispersion and distributional discrepancy, prove why discrepancy minimization inflates variance under predictor bias, and distinguish pure spread matching from joint discrepancy calibration (Section~\ref{sec:fidelity}).
\item \textbf{Controlled attribution in low-data sequencing.} Across distant source proteomes, count-matched replay and fixed-update controls, a ten-seed stochastic ablation, two sequencers, and matched-calibration four-generator benchmarks, we isolate sequence coverage, predictor adaptation, and stochastic rendering (Section~\ref{sec:utility}).
\item \textbf{Open-source synthetic proteome atlas and benchmark.} Beyond validating downstream gains in multi-run transfer, candidate reranking, database rescoring, and PTM ranking, we release a 5.08-million-spectrum human and PTM reference atlas plus a 432,000-spectrum multi-generator benchmark and zero-GPU evaluation suite to lower entry barriers for the community (Section~\ref{sec:ecosystem}).
\end{enumerate}

\section{Related work}

\paragraph{De novo peptide sequencing.}
DeepNovo~\cite{deepnovo} introduced neural ladder decoding, and Casanovo~\cite{casanovo} framed sequencing as Transformer spectrum-to-sequence translation, followed by diffusion refinement in InstaNovo~\cite{instanovo}, parallel decoding in $\pi$-\allowbreak PrimeNovo~\cite{prime}, and large-scale pretraining in MassNet~\cite{massnet}. NovoBench~\cite{novobench} standardized benchmarks, and Wen and Noble~\cite{multispecies} established strict isoleucine/leucine-merged backbone splitting. Rather than altering decoder architecture, we reshape the training distribution when labeled target scans are scarce.

\paragraph{Fragment predictors and spectrum simulation.}
Prosit~\cite{prosit,prosit2020hcd}, MS2PIP~\cite{ms2pip}, AlphaPeptDeep~\cite{apd} (which also supports transfer learning across instruments), Carafe~\cite{carafe}, and Prosit-PTM~\cite{prositptm} predict deterministic point intensities for library search~\cite{p2,mistle} and rescoring~\cite{ms2rescore,scopenovo,tims,ms2updated}, omitting scan-to-scan peak dropout. Pep2Prob~\cite{pep2prob} predicts sequence- and charge-conditioned per-ion marginal detection probabilities, but does not couple intensity-dependent survival with continuous intensity fluctuations, isotopes, or background noise to synthesize complete training spectra. Pipeline simulators~\cite{masssim,synthedia,timsim} target identification benchmarking. In the closest prior training study, McDonnell et al.~\cite{mcd} combined Prosit predictions with length-based peak deletion, log-normal background ions, and empirical mass-error mixtures for purely synthetic training, recovering 77\% of real-data recall. REPLICA instead learns intensity-conditioned survival and heteroscedastic dispersion directly from repeated scans, calibrates repeat variability via angular energy decomposition, and augments scarce target measurements across unrelated proteomes to substantially surpass both measured-only and replay training.

%% file: sections/generator.tex
\section{Generating Replicate Spectra}
\label{sec:gen}

For a peptide sequence $p$, precursor charge $z$, and acquisition profile $s$, a tandem mass spectrum $X = \{(m_r, y_r)\}_{r=1}^M$ is a variable-length list of peak \mz{} values and relative intensities. REPLICA composes exact fragment-mass calculation $M(p)$, a neural intensity predictor $f_\theta$, and a stochastic observation model $T_s$:
\begin{equation}
 X = T_s\big(M(p),\, f_\theta(p,z,s),\, \xi\big),\quad \xi\sim P_s .
 \label{eq:factorization}
\end{equation}
Here $M(p)$ determines candidate fragment masses from chemistry, $f_\theta(p,z,s)$ predicts clean intensities on those candidates, and $\xi \sim P_s$ supplies random draws for a single scan (Figure~\ref{fig:generator}). Holding $(p,z,s)$ fixed and resampling $\xi$ produces distinct simulated repeats.

\subsection{Fragment geometry and intensity predictor}

A peptide of length $L$ has $L-1$ internal amide bonds. Let $P_i$ and $S_i$ denote the prefix and suffix residue mass sums at cleavage $i \in \{1,\dots,L-1\}$. At fragment charge $z_f \in \{1,2\}$, monoisotopic \mz{} values of N-terminal $\mathrm{b}$ ions and C-terminal $\mathrm{y}$ ions follow mass conservation~\cite{nomenclature,ions}:
\begin{equation}
 m_i^{\mathrm b}=\frac{P_i}{z_f}+m_p,\qquad
 m_i^{\mathrm y}=\frac{S_i+m_{\mathrm{H_2O}}}{z_f}+m_p,
\end{equation}
where $m_p$ is the proton mass; subtracting $\mathrm{CO}$, $\mathrm{H_2O}$, or $\mathrm{NH_3}$ before charge division defines $\mathrm{a}$ ions and neutral losses. Indexing lengths $i \in \{1,\dots,29\}$, series $\{\mathrm{b},\mathrm{y},\mathrm{a}\}$, loss states $\{\text{none}, -\mathrm{H_2O}, -\mathrm{NH_3}\}$, and charges $\{1,2\}$ yields $29\times 3\times 3\times 2 = 522$ fragment slots, masked by $v \in \{0,1\}^{522}$ to exclude $i \ge L$ and masses outside $(0,2000)$~Th.

Residue tokens (including modifications), positions, precursor charge $z$, and instrument $s$ are embedded to width $d=512$, summed at each position, and encoded by six pre-norm Transformer layers~\cite{transformer} (eight heads, $4d$ GELU feed-forward). Learned 522-slot queries cross-attend once to the encoded peptide, pass through a residual feed-forward block and softplus head $\hat I_k = \log(1 + \exp(w^\top q_k))$, and output clean intensities $\hat I \in \mathbb{R}_{\ge 0}^{522}$ ($\approx 22\text{M}$ parameters). Training matches observed peaks within $0.02$~Th of valid slots, normalizes observed intensities $I$ to the base peak, and minimizes masked cosine distance:
\begin{equation}
 \mathcal L(\theta) = 1-\cos\big(v\odot \hat I,\, v\odot I\big),
\end{equation}
using mixed-precision AdamW (batch size 512, peak learning rate $1.5\times 10^{-4}$ with 600-step warmup and cosine decay to $10^{-6}$, decoupled weight decay $0.01$, gradient clipping $1.0$, 16 adaptation epochs). Pretrained on MassIVE-KB Orbitrap spectra~\cite{massivekb}, $f_\theta$ is adapted once on four public human HeLa runs to form a reusable timsTOF profile requiring zero target-species generator scans, or optionally calibrated on the sequencer's own target training split at zero extra labeling cost.

\subsection{Stochastic observation renderer}

Repeated scans of identical peptide--charge precursors define two piecewise-linear empirical curves across relative-intensity knots: a detection survival probability $q_s$ and a log-normal fluctuation scale $c_s$ (knot values in Appendix~\ref{app:filters}). Given slot inputs $\tilde I_k$, the renderer samples fragment presence $u_k$ and intensity $J_k$:
\begin{equation}
 \begin{aligned}
 u_k &\sim \mathrm{Bernoulli}\big(\min\{1,\, g\, q_s(\tilde I_k)\}\big),\\
 J_k &= u_k \tilde I_k \exp(\epsilon_k),\quad
 \epsilon_k \sim \mathcal N\big(0,\, c_s(\tilde I_k)^2\big),
 \end{aligned}
 \label{eq:render}
\end{equation}
with $g=1$ in standard profiles. Although cosine loss is radially scale-invariant ($\langle \nabla_{\hat I}\mathcal{L}, \hat I\rangle = 0$), decoupled weight decay on the readout projection $w$ combined with the softplus intercept $\log 2$ anchors $\hat I$ to a stable empirical scale. Specifically, our primary complete-MGF libraries (Tables~\ref{tab:mainresult}--\ref{tab:ablation}, \ref{tab:nested}--\ref{tab:coli}) evaluate $q_s$ and $c_s$ on direct softplus outputs at a 6\% cutoff (shared 3\% cutoff in Table~\ref{tab:nested}), Section~\ref{sec:angle} compares direct softplus against unit-max normalization ($\tilde I_k = \hat I_k / \max_j \hat I_j$) and calibrated curve multipliers $(a,b)$, and the packaged \texttt{REPLICA-Bench} repeat simulator quantizes unit-max amplitudes as $q_8 = \mathrm{round}(255\sqrt{\tilde I_k})$ so $(q_8/255)^2 \in [0, 1]$ maps scale-invariantly onto the knot domain at a 3\% cutoff. Surviving ions ($u_k=1$) expand into three averagine isotope peaks~\cite{averagine} spaced by $1.00335/z_f$~Th, receive Poisson background peaks and $8$-ppm Gaussian \mz{} jitter, and undergo base-peak normalization and thresholding (median 104 Orbitrap and 27 HeLa timsTOF peaks).

\subsection{Input construction and split hygiene}

All splits collapse isobaric $\mathrm{I}$ and $\mathrm{L}$~\cite{multispecies}. All primary sequencing benchmarks---the 8,324- and 1,711-scan \celeg{} splits, the 5,340-scan \ecoli{} multi-run split, and the Nine-species splits---ingest complete, unannotated MGF scan peak lists with identical label-blind preprocessing (retaining peaks in 50--2,500~Th above 1\% relative intensity and $>2$~Da from the precursor \mz{}, requiring $\ge 20$ peaks); reference labels are used strictly after decoding, and every arm within a benchmark shares the exact same held-out measured validation split for early stopping. Separate 192-step mechanistic panels in Sections~\ref{sec:matched}--\ref{sec:gencomp} evaluate MaxQuant-assigned fragment lists to isolate backbone ladder mechanics from chimeric co-isolation (Appendix~\ref{app:filters}).

%% file: sections/fidelity.tex
\section{Spectral Fidelity and Repeat Dispersion}
\label{sec:fidelity}

A useful spectrum generator should both match measured fragmentation patterns and reproduce the variability across repeated scans of the same peptide~\cite{quality,alaa}. We evaluate fragment and full-spectrum fidelity across instruments and species, and then analyze how repeat dispersion governs renderer calibration.

\begin{figure*}[t]
\centering
\includegraphics[width=\textwidth]{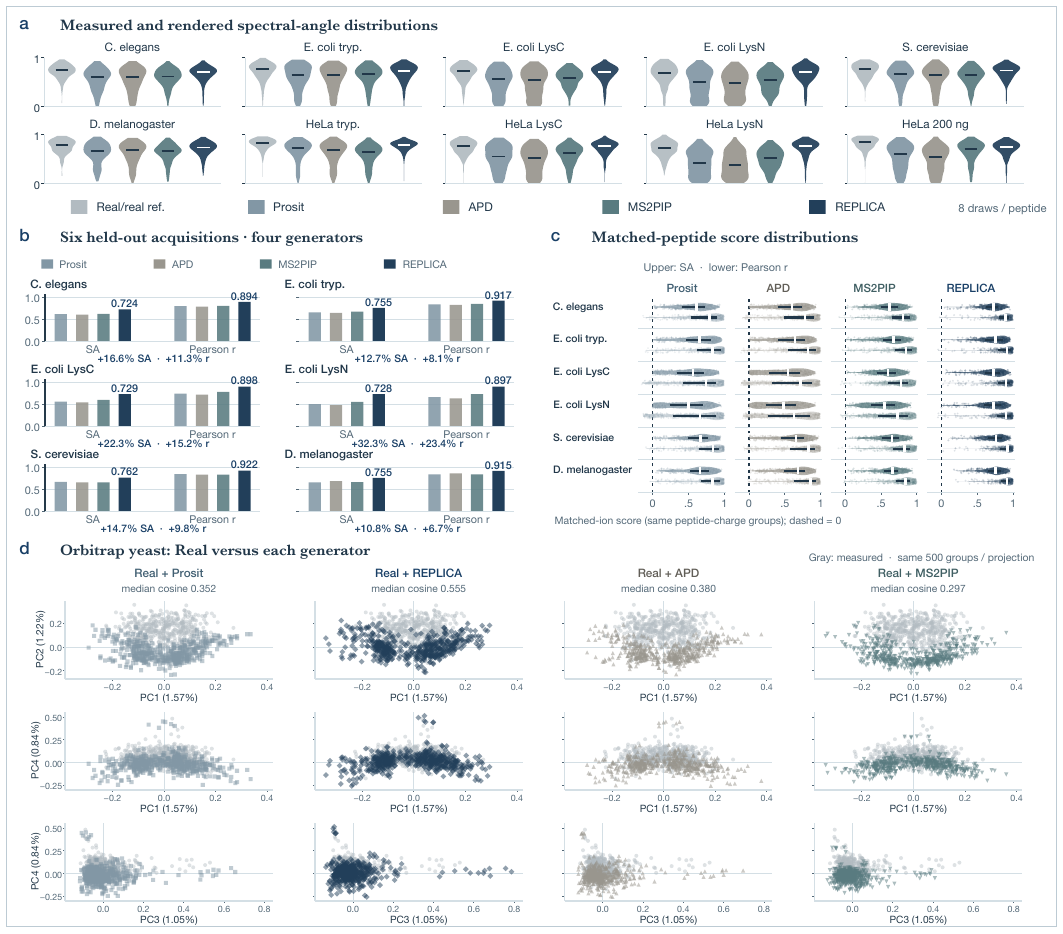}
\caption{Fragment agreement and full-spectrum similarity. (a) Matched-ion spectral angle (SA) distributions across six held-out timsTOF acquisitions and four HeLa conditions; ticks mark medians, gray densities show measured repeats, and REPLICA pools eight draws per peptide. (b,c) Point-predictor SA and Pearson correlation $r$ before rendering, with percentages showing REPLICA's relative SA lead over the strongest comparator. (d) Shared-PCA views and binned full-spectrum cosines on 500 yeast Orbitrap groups rendered through a common yeast profile.}
\Description{REPLICA achieves the highest median spectral angle and Pearson correlation across all six held-out timsTOF acquisitions and the highest full-spectrum cosine similarity on yeast Orbitrap groups.}
\label{fig:fidelity}
\end{figure*}

\subsection{Agreement across instruments and full spectra}

\begin{table}[t]
\caption{Fidelity summary comparing REPLICA with Prosit, AlphaPeptDeep (APD), and MS2PIP. Orbitrap and timsTOF rows average species or acquisition medians of matched-ion spectral angle (SA); per-dataset scores are in Table~\ref{tab:transfer}.}
\label{tab:fidsummary}
\centering\footnotesize
\setlength{\tabcolsep}{2.5pt}
\RepTable
\begin{tabular*}{\linewidth}{@{\extracolsep{\fill}\hspace{2pt}}lrrrrr@{\hspace{2pt}}}
\RepTop
\RepBand{TabHead}
\RepHead{Benchmark} & \RepHead{Prosit} & \RepHead{APD} & \RepHead{MS2PIP} & \RepHead{REPLICA} & \RepHead{Lead}\\
\RepLine
Orbitrap $\mathrm{b}/\mathrm{y}$ SA (8 species) & 0.639 & 0.665 & 0.607 & \RepValue{0.781} & \RepPos{8/8}\\
\RepBand{TabStripe}
timsTOF $\mathrm{b}/\mathrm{y}$ SA (6 sets) & 0.610 & 0.601 & 0.626 & \RepValue{0.742} & \RepPos{6/6}\\
Yeast full-spectrum cosine & 0.352 & 0.380 & 0.297 & \RepValue{0.555} & \RepPos{$+46.1\%$}\\
\RepBand{TabFocus}
\celeg{} rendered cosine & 0.830 & 0.800 & 0.910 & \RepValue{0.940} & \RepPos{$+3.3\%$}\\
\RepBottom
\end{tabular*}
\end{table}

We evaluate predicted intensities on theoretical $\mathrm{b}/\mathrm{y}$ ladders (retaining zeros for absent ions) using spectral angle $\mathrm{SA}(x,y)=1-2\arccos(\cos(x,y))/\pi$~\cite{prosit} and Pearson correlation $r$ against Prosit, AlphaPeptDeep, and MS2PIP at their best collision energies. REPLICA achieves the highest median SA and Pearson $r$ in all 14 benchmarks across Orbitrap and timsTOF instruments (Tables~\ref{tab:fidsummary} and~\ref{tab:transfer}, Appendix~\ref{app:point}). In leave-one-species-out Orbitrap tests across eight species (excluding evaluation backbones prior to adaptation), REPLICA reaches a species-mean median SA of 0.781 compared with 0.665 for AlphaPeptDeep, reaching 0.847 on yeast and 0.827 on rice bean. Across six held-out timsTOF acquisitions (286--300 shared pairs each), the reusable HeLa-adapted REPLICA predictor exceeds the strongest pretrained comparator by 10.8\%--32.3\% in relative SA (Figure~\ref{fig:fidelity}b,c), including non-tryptic \ecoli{} LysC (0.729 vs.\ 0.596) and LysN (0.728 vs.\ 0.551). Adapted models also reach 0.75--0.81 median SA on four modification classes and 0.852--0.872 across LysC, GluC, and chymotrypsin digests (Appendix~\ref{app:mods}).

Comparing complete peak lists including isotopes and background (binned at 1~Th over 140--2,000~Th, square-root transformed, and unit-normalized) across 500 yeast Orbitrap peptide--charge groups passed through a common yeast renderer (Figure~\ref{fig:fidelity}d), REPLICA reaches a median cosine of 0.555, well above AlphaPeptDeep (0.380), Prosit (0.352), and MS2PIP (0.297). Across 61,817 repeated scan pairs spanning seven MSNet species, REPLICA also yields the smallest median excess distance above real repeats in every species (Figure~\ref{fig:msnet}).

\begin{table}[t]
\caption{Calibration of generated-to-measured repeat dispersion ($D_g / D_r$, target $1.00$) and angular discrepancy $G$ on held-out peptide--charge groups (details in Appendix~\ref{app:calibration}).}
\label{tab:spread}
\centering\footnotesize
\setlength{\tabcolsep}{2.8pt}
\RepTable
\begin{tabular*}{\linewidth}{@{\extracolsep{\fill}\hspace{3pt}}lrr@{\hspace{3pt}}}
\RepTop
\RepBand{TabHead}
\RepHead{Acquisition and calibration} & \RepHead{Dispersion $D_g/D_r$} & \RepHead{Discrepancy $G$}\\
\RepLine
Mouse, Orbitrap (fitted profile) & \RepValue{1.050} & ---\\
\RepBand{TabStripe}
HeLa, timsTOF (unnormalized) & 0.775 & ---\\
\celeg{}, timsTOF: unnormalized & 0.628 & 0.0827\\
\RepBand{TabStripe}
\celeg{}, timsTOF: scale-normalized & 0.826 & 0.0730\\
\celeg{}, timsTOF: $G$-calibrated & 1.225 & \RepName{TabAPD}{0.0621}\\
\RepBand{TabFocus}
\celeg{}, timsTOF: spread-calibrated & \RepValue{1.014} & 0.0667\\
\RepBottom
\end{tabular*}
\end{table}

\subsection{Why anchor similarity can hide missing variation}
\label{sec:angle}

Fix a peptide, charge, and acquisition. Let $X,X'$ be independent measured repeats and $Y,Y'$ independent generator draws under angular distance $d=1-\mathrm{SA}$, with real dispersion $D_r=\mathbb E\,d(X,X')$, generated dispersion $D_g=\mathbb E\,d(Y,Y')$, and cross-distance $C=\mathbb E\,d(X,Y)$. A deterministic prediction minimizing $\mathbb E_X d(X,y)$ achieves $C \le D_r$ even though $D_g = 0$, showing that anchor similarity alone cannot verify realistic variation.

For a uniformly random unit normal $h$, let $p_r(h) = \mathbb{P}(\langle h, X\rangle > 0)$ and $p_g(h) = \mathbb{P}(\langle h, Y\rangle > 0)$, assigning fair independent signs to zero vectors so $d=1$. By random hyperplane rounding~\cite{charikar}, $h$ separates two vectors with probability $d/2$. Averaging cross-pair and within-group separation probabilities over $h$ gives the angular energy-distance identity~\cite{energy}:
\begin{equation}
 C-D_r = \frac{D_g-D_r}{2}
       + \underbrace{2\,\mathbb E_h\!\left[\big(p_r(h)-p_g(h)\big)^2\right]}_{G\;\ge\;0}.
 \label{eq:spread}
\end{equation}
When generated repeats are under-dispersed ($D_g < D_r$), the negative first term cancels part of the distributional discrepancy $G$, so generated draws can match anchor similarity while underestimating scan-to-scan variability. Equation~\eqref{eq:spread} defines two renderer calibration objectives on development repeats: minimizing full angular discrepancy $G = C - (D_r + D_g)/2$, or matching pure dispersion $D_g / D_r \to 1$.

\begin{proposition}[Dispersion inflation under predictor bias]
\label{prop:inflation}
Let measured unit vectors on a first-quadrant circular arc take equiprobable angles $m \pm a$ and generated draws take equiprobable angles $m + b \pm s$ ($s \ge 0$) around a predictor with directional offset $b > 2a > 0$, where $a \le m$ and $m + 2b + a \le \pi/2$ so every $s \in [0, b+a]$ stays in $[0, \pi/2]$. Then $(\pi/2)G(s) = \tfrac{1}{2}(b - a + \max\{a, |b-s|\})$, and every feasible minimizer $s^*$ lies in $[b-a, b+a]$, strictly inflating $D_g / D_r = s^*/a > 1$.
\end{proposition}
\begin{proof}
Because $m - a \ge 0$, $m + b - (b+a) = m - a \ge 0$, and $m + b + (b+a) \le \pi/2$, the interval $[b-a, b+a]$ is interior-feasible. Averaging $|\theta_1-\theta_2|/(\pi/2)$ over the four equiprobable pairs gives $(\pi/2)D_r = a$, $(\pi/2)D_g = s$, and $(\pi/2)C(s) = \tfrac{1}{2}(b + s + \max\{a, |b-s|\})$, so $(\pi/2)G(s) = \tfrac{1}{2}(b - a + \max\{a, |b-s|\})$, whose global minimum $b/2$ holds iff $|b-s| \le a$, yielding $s^* \ge b - a > a$ and $D_g/D_r > 1$.
\end{proof}

Held-out evaluation on 1,544 \celeg{} backbones confirms both regimes (Table~\ref{tab:spread}): unit-max slot normalization raises dispersion from 0.628 to 0.826 without altering point SA; tuning noise multipliers for $G$ yields 1.225 while achieving the lowest discrepancy ($0.0621$), whereas spread calibration recovers measured repeat variability at 1.014 alongside mouse Orbitrap at 1.050---and achieves significantly lower discrepancy $G$ than a dispersion-matched constant-dropout homoscedastic log-normal baseline (Appendix~\ref{app:calibration}).

\input{tables/mainresult}

%% file: tables/mainresult.tex
\begin{table*}[t]
\caption{Full-peptide recall on 8,324 accepted \celeg{} timsTOF test spectra across three augmentation regimes: cross-proteome synthesis from four disjoint source proteomes (three-seed means), extreme data scarcity against measured-only and count-matched replay controls, and shared-candidate library scaling from 43,841 to 186,880 spectra against the strongest external generator at each row.}
\label{tab:mainresult}
\centering\small
\RepTable
\begin{tabular*}{\linewidth}{@{\extracolsep{\fill}\hspace{3pt}}lrrlrrr@{\hspace{3pt}}}
\RepTop
\RepBand{TabHead}
\RepHead{Comparison} & \RepHead{Inputs} & \RepHead{Synthetic} & \RepHead{Compared with} & \RepHead{Baseline (\%)} & \RepHead{REPLICA (\%)} & \RepHead{Gain (pp)}\\
\RepLine
\celeg{} source & 1,000 & 116,984 & Measured only & 27.43 & 36.62 & \RepPos{$+9.19$}\\
\RepBand{TabStripe}
\emph{Brugia} source & 1,000 & 114,213 & Measured only & 27.43 & 37.23 & \RepPos{$+9.80$}\\
\RepBand{TabFocus}
\emph{Drosophila} source & 1,000 & 117,232 & Measured only & 27.43 & \RepValue{37.60} & \RepValue{+10.17}\\
\emph{Arabidopsis} source & 1,000 & 117,980 & Measured only & 27.43 & 36.77 & \RepPos{$+9.34$}\\
\RepLine
Low-data training & 100 & 65,360 & Measured only & 22.59 & 34.27 & \RepPos{$+11.69$}\\
\RepBand{TabFocus}
Matched training count & 100 & 65,360 & Replay & 25.70 & \RepValue{34.27} & \RepValue{+8.58}\\
Low-data training & 250 & 65,360 & Measured only & 26.68 & 34.43 & \RepPos{$+7.75$}\\
\RepBand{TabFocus}
Matched training count & 250 & 65,360 & Replay & 26.80 & \RepValue{34.43} & \RepValue{+7.63}\\
\RepLine
Shared library & 1,000 & 43,841 & Prosit & 33.57 & 36.67 & \RepPos{$+3.10$}\\
\RepBand{TabStripe}
Shared library & 5,000 & 43,841 & Prosit & 36.14 & 38.61 & \RepPos{$+2.47$}\\
\RepBand{TabFocus}
Shared library & 1,000 & 186,880 & AlphaPeptDeep & 32.44 & \RepValue{38.26} & \RepValue{+5.83}\\
\RepBand{TabFocus}
Shared library & 5,000 & 186,880 & Prosit & 35.26 & \RepValue{41.29} & \RepValue{+6.03}\\
\RepBottom
\end{tabular*}
\end{table*}

%% file: sections/utility.tex
\section{Data-Efficient De Novo Sequencing}
\label{sec:utility}

We fine-tune Orbitrap-pretrained Casanovo 5.2.0~\cite{casanovo} (and InstaNovo v1.0.0~\cite{instanovo}) on scarce target timsTOF spectra, scoring standard mass-matched full-peptide recall across accepted test scans with blank outputs counted as errors (Appendix~\ref{app:filters}). In Sections~\ref{sec:lowdata}--\ref{sec:dose}, all training, validation, and test scans are complete, label-independent MGF peak lists, and REPLICA reuses its fixed human HeLa timsTOF profile with zero \celeg{} generator-fitting scans.

\subsection{Cross-proteome and low-data augmentation}
\label{sec:lowdata}

\paragraph{Cross-proteome sequence portability.}
Holding 1,000 measured \celeg{} inputs fixed across three training seeds on 8,324 complete MGF test scans, we draw synthetic peptide libraries separately from four distant proteomes---\celeg{}, \emph{Brugia}, \emph{Drosophila}, and \emph{Arabidopsis}---excluding all measured training, validation, and test backbones. Every source proteome raises mean recall by 9.19--10.17 percentage points (pp) over measured-only training, from 27.43\% to 36.62\%--37.60\% (Table~\ref{tab:mainresult}, Appendix~\ref{app:source}). All four libraries fall within 0.98~pp, with \emph{Drosophila} (37.60\%) and \emph{Arabidopsis} (36.77\%) matching or exceeding \celeg{}: sequencing a new organism on a characterized analyzer requires neither a target-species reference proteome nor extra generator-calibration scans.

\paragraph{Low-input scarcity, replay, and label accounting.}
With 100 (64 usable) or 250 (162 usable) measured training inputs on the 8,324-scan complete-MGF benchmark, augmentation with the reusable HeLa profile raises recall from 22.59\% to 34.27\% ($+11.69$~pp) and from 26.68\% to 34.43\% ($+7.75$~pp). Repeating the surviving real scans to match the exact 65,424 and 65,522 training rows reaches only 25.70\% and 26.80\%, leaving REPLICA ahead of count-matched replay by 8.58~pp (714 peptides) and 7.63~pp (635 peptides; Table~\ref{tab:mainresult}). Fixing epoch size at 10,948 rows across $5{:}1$, $2{:}1$, and $1{:}1$ mixtures likewise beats replay by 6.65--7.40~pp at both budgets (Table~\ref{tab:exposure}). Because this historical split uses a shared 1,609-scan validation set across all arms (bringing total labeled target scans to 1,709 and 1,859; Table~\ref{tab:design}), these experiments isolate scarcity in sequencer training inputs; Section~\ref{sec:matched} separately verifies that pre-fixing stopping at step 192 with zero target validation selection preserves clear augmentation gains at 1,000 inputs.

\subsection{Disjoint dose sweep and stochastic ablation}
\label{sec:dose}

\begin{table}[t]
\caption{Disjoint dose sweep on 1,711 complete \celeg{} MGF scans with zero peptide-backbone overlap across measured splits (three-seed paired mean $\pm$ SD).}
\label{tab:dose}
\centering\small
\RepTable
\begin{tabular*}{\linewidth}{@{\extracolsep{\fill}\hspace{3pt}}rrrrr@{\hspace{3pt}}}
\RepTop
\RepBand{TabHead}
\RepHead{Measured} & \RepHead{Added} & \RepHead{Baseline} & \RepHead{Augmented} & \RepHead{Gain (pp)}\\
\RepLine
1,000 & 10,000 & 31.25 & 34.40 & \RepPos{$+3.15\pm1.27$}\\
\RepBand{TabStripe}
 & 50,000 & 31.25 & 33.67 & \RepPos{$+2.42\pm1.54$}\\
\RepBand{TabFocus}
 & 100,000 & 31.25 & \RepValue{35.14} & \RepValue{$+3.89\pm1.02$}\\
\RepLine
\RepBand{TabStripe}
5,000 & 10,000 & 33.88 & 36.39 & \RepPos{$+2.51\pm2.04$}\\
\RepBand{TabFocus}
 & 50,000 & 33.88 & \RepValue{37.68} & \RepValue{$+3.80\pm2.02$}\\
\RepBand{TabStripe}
 & 100,000 & 33.88 & 37.03 & \RepPos{$+3.15\pm2.28$}\\
\RepBottom
\end{tabular*}
\end{table}

Across nested pools of 10k, 50k, and 100k novel backbones excluded from measured training, validation, and test splits on 1,711 complete MGF scans (24 runs over three seeds; Table~\ref{tab:dose}), augmentation improves all six settings by 2.42--3.89~pp (mean 3.15~pp). Notably, 1,000 real inputs + 100k REPLICA spectra (35.14\%) surpass 5,000 real inputs alone (33.88\%) by 1.26~pp, while novel backbones (35.30\%) outperform generating fresh draws of seen training peptides (34.31\%).

\begin{table}[t]
\caption{Ten-seed ablation (80 paired runs on 1,711 complete MGF scans) separating intensity prediction from stochastic rendering. Recall is in \%; differences are in percentage points.}
\label{tab:ablation}
\centering\small
\RepTable
\begin{tabular*}{\linewidth}{@{\extracolsep{\fill}\hspace{3pt}}lrr@{\hspace{3pt}}}
\RepTop
\RepBand{TabHead}
\RepHead{Training condition} & \RepHead{1,000 inputs} & \RepHead{5,000 inputs}\\
\RepLine
\RepBand{TabBase}
Measured only & 30.81 & 34.48\\
\RepBand{ProBlue!10}
\RepName{TabProsit}{Prosit}, deterministic & 29.15 & 32.72\\
\RepName{RepBlue}{REPLICA}, deterministic & 32.85 & 35.87\\
\RepBand{TabFocus}
\RepName{RepBlue}{REPLICA}, sampled & \RepValue{34.10} & \RepValue{36.87}\\
\RepLine
\RepPos{Sampled $-$ measured} & $+3.29$ & $+2.38$\\
\RepBand{TabStripe}
\RepPos{Sampled $-$ deterministic} & $+1.25$ & $+0.99$\\
\RepBottom
\end{tabular*}
\end{table}

Across ten paired seeds sharing 150,000 candidates and identical stopping rules on complete MGF scans (80 runs; Table~\ref{tab:ablation}), unadapted deterministic Prosit lowers recall ($-1.66$ and $-1.76$~pp), deterministic REPLICA adds 2.04 and 1.39~pp, and stochastic rendering adds a further 1.25~pp at 1,000 inputs and 0.99~pp at 5,000 inputs. Sampled REPLICA beats measured-only training in all ten seeds at both budgets and beats deterministic REPLICA in eight of ten seeds, with statistically significant paired gains in 1,000-input peptide recall and in residue precision at both budgets ($+1.28$ and $+1.41$~pp; Appendix~\ref{app:seeds}).

\subsection{Simple-noise controls and zero-validation stopping}
\label{sec:matched}

\begin{figure*}[t]
\centering
\includegraphics[width=\textwidth]{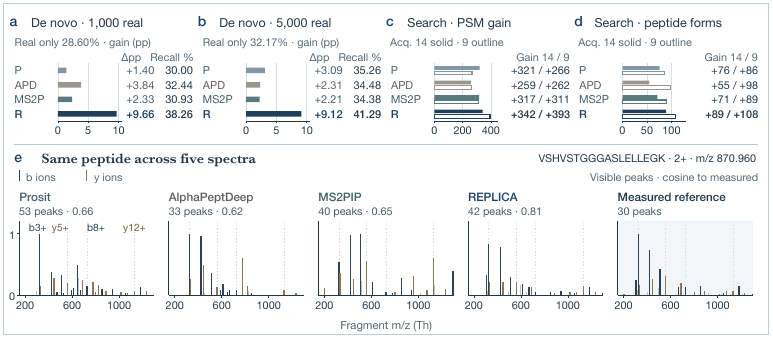}
\caption{Library scaling, database rescoring, and spectrum agreement. (a,b) Recall gains (pp) and absolute recall on 8,324 complete \celeg{} MGF scans with 186,880 shared 3\%-cutoff spectra across Prosit (P), AlphaPeptDeep (APD), MS2PIP (MS2P), and REPLICA (R). (c,d) Net PSM and peptide-form gains over Sage+mokapot at 1\% FDR on two complete PXD056078 runs. (e) Matched \texttt{VSHVSTGGGASLELLEGK}$^{2+}$ traces.}
\Description{Bar charts showing REPLICA leading external generators by 5.83 and 6.03 percentage points on 186,880 shared spectra and achieving the largest PSM and peptide-form gains in Sage+mokapot rescoring, paired with a five-trace fragment comparison.}
\label{fig:utility}
\end{figure*}

\input{tables/matched}
\input{tables/coverage}

How much does intensity-conditioned rendering add beyond constant-rate dropout and homoscedastic noise? Holding the predictor, 1,000 identities, and 192-step budget fixed across five seeds (Table~\ref{tab:matched}, Appendix~\ref{app:calibration}), REPLICA's empirical curves attain significantly lower discrepancy $G$ than constant-dropout log-normal noise at matched dispersion ($0.0667$ vs.\ $0.0681$, paired difference $-0.00139$) and overall ($0.0621$). Selected ahead of testing on 512 validation backbones, \emph{REPLICA curves, $G$} (51.65\% and 49.22\%) beats replay ($+1.12$ and $+0.96$~pp), deterministic templates ($+0.24$ and $+0.39$~pp, winning 5/5 seeds on 4,000 backbones), and $G$-tuned constant log-normal noise (51.09\% and 49.12\%), while trailing $G$-tuned constant additive noise on 1,500 backbones (51.88\%) and $R$-tuned constant log-normal noise on 4,000 backbones (49.44\%). At $N=4{,}000$ identities ($3\times 3$ seeds; Table~\ref{tab:cover}), \emph{REPLICA ($G$)} beats replay in 9/9 runs on both panels, slightly exceeds $R$-tuned constant log-normal noise (50.01\% vs.\ 49.94\% within-study; 56.97\% vs.\ 56.72\% on Nine-species yeast, vs.\ 57.13\% deterministic), and beats $G$-tuned constant additive noise across all seven rows in Table~\ref{tab:crossmain}. Step 192 was frozen as the modal validation-loss minimum on the initial sweep; InstaNovo at fixed step 192 with \emph{zero} target validation selection gains $+1.60$~pp within-study, $+1.29$~pp on 3,000 Nine-species yeast backbones, and $+1.20$~pp across the nine species-resolved panels (Appendices~\ref{app:cross} and~\ref{app:species}).

\subsection{Generator comparisons and library scaling}
\label{sec:gencomp}

\begin{table}[t]
\caption{Matched-calibration four-generator benchmark vs.\ replay (five paired seeds, 192 updates, frozen base predictors calibrated on the same 610 or 3,023 target scans). Pooled assigned averages the four 2,000-spectrum settings (8,000 spectra/seed), winning all five paired seeds; Nine-species evaluates 4,608 complete Orbitrap MGF scans across nine organisms.}
\label{tab:equalgen}
\centering\footnotesize
\setlength{\tabcolsep}{2.0pt}
\RepTable
\begin{tabular*}{\linewidth}{@{\extracolsep{\fill}\hspace{2pt}}lrrrrrr@{\hspace{2pt}}}
\RepTop
\RepBand{TabHead}
\RepHead{Panel} & \RepHead{Budget} & \RepHead{Replay} & \RepHead{Prosit} & \RepHead{APD} & \RepHead{MS2PIP} & \RepHead{REPLICA}\\
\RepLine
Yeast & 610 & 37.76 & 38.86 & 38.93 & 38.78 & \RepValue{39.14}\\
\RepBand{TabStripe}
Yeast & 3,023 & 40.43 & 40.45 & 40.42 & 40.45 & \RepValue{40.89}\\
\emph{Drosophila} & 610 & 41.68 & 42.85 & 42.81 & 42.96 & \RepValue{43.14}\\
\RepBand{TabStripe}
\emph{Drosophila} & 3,023 & 44.33 & 44.67 & 44.55 & 44.52 & \RepValue{45.02}\\
\RepLine
\RepBand{TabFocus}
\RepHead{Pooled assigned} & --- & 41.05 & 41.71 & 41.68 & 41.68 & \RepValue{42.05}\\
\RepLine
Nine-species MGF & 610 & 67.26 & 66.56 & 66.43 & 66.55 & \RepValue{66.71}\\
\RepBand{TabStripe}
Nine-species MGF & 3,023 & 66.32 & 66.10 & 66.09 & 66.19 & \RepValue{66.35}\\
\RepBottom
\end{tabular*}
\end{table}

Three protocols compare REPLICA against Prosit, AlphaPeptDeep, and MS2PIP with zero extra target-labeling scans:
(1)~\textbf{Matched frozen calibration (50 fits, five seeds):} Calibrating all four frozen predictors on the sequencer's 610 or 3,023 timsTOF training scans (192 updates; Table~\ref{tab:equalgen}), REPLICA achieves the highest mean recall among the four generators in all six settings ($+0.15$ to $+0.44$~pp). Pooled across the four in-domain Yeast and \emph{Drosophila} settings (8,000 paired evaluations per seed), REPLICA (42.05\%) beats Replay ($+1.00$~pp), Prosit ($+0.34$~pp), MS2PIP ($+0.37$~pp), and AlphaPeptDeep ($+0.37$~pp) in all five independent seeds with strictly positive seed-level $t$-intervals. On cross-instrument Orbitrap complete MGF scans (Nine-species), timsTOF-calibrated synthetic spectra trail unadapted replay at 610 scans under analyzer shift and match replay at 3,023 scans (66.35\% vs.\ 66.32\%), with REPLICA attaining the highest mean among the four generators at both budgets (winning 5/5 paired seeds against AlphaPeptDeep at 610 scans and against Prosit at 3,023 scans; Appendix~\ref{app:reuse}).
(2)~\textbf{Shared renderer on complete MGF scans:} Across 24,290 shared candidates on 8,324 complete \celeg{} MGF scans (Appendix~\ref{app:nested}), REPLICA (36.28\%) beats MS2PIP (34.33\%, $+1.95$~pp), AlphaPeptDeep (33.78\%), Prosit (33.25\%), and measured-only (28.60\%), and leads sampled Prosit by 3.78~pp on 50,704 shared rows.
(3)~\textbf{Target-adapted scaling:} Adapting REPLICA on the sequencer's target training scans before scaling shared libraries from 43,841 to 186,880 candidates at a 3\% cutoff (Figure~\ref{fig:utility}a,b, Table~\ref{tab:nested}), static external predictors plateau or decline in five of six cases ($-0.31$ to $-3.57$~pp), whereas adapted REPLICA rises by 1.60 and 2.68~pp to 38.26\% and 41.29\%, leading the strongest static external baseline by 5.83 and 6.03~pp.

\section{Downstream Validation and Open Community Resources}
\label{sec:ecosystem}

\input{tables/ptm}
\input{tables/qc}

\paragraph{Multi-run transfer, reranking, search, and PTM ranking.}
Across 12 held-out \ecoli{} MGF runs (5,340 complete scans; Table~\ref{tab:coli}), the unchanged HeLa profile lifts recall from 18.75\% to 25.39\% ($+6.64$~pp at 50k) at 100 inputs, 24.25\% to 27.68\% ($+3.43$~pp) at 250, and 28.43\% to 30.49\% ($+2.06$~pp) at 1,000, beating count-matched 500k replay at all three budgets (Appendix~\ref{app:external}). Complementing spectrum-similarity reranking~\cite{scopenovo}, REPLICA intensities raise frozen Casanovo recall from 54.18\% (width-1) to 55.51\% (width-5), 56.79\% (mass filter), and 57.65\% ($+0.86$~pp over mass; Appendix~\ref{app:rerank}), and lift public Casanovo across 134,813 Nine-species MGF backbones in all nine species from 70.18\% to 71.75\% (mass) and 72.12\% (77.02\% pooled recall, net $+2{,}607$ peptides; Table~\ref{tab:census}). In Sage+mokapot~\cite{sage,mokapot} rescoring on two PXD056078 runs (Figure~\ref{fig:utility}c,d), REPLICA adds 342 and 393 PSMs and 89 and 108 peptide forms at 1\% FDR, beating all three external predictors (Appendix~\ref{app:search}). Combining frozen 22M REPLICA embeddings with 6B ESM~C~6B~\cite{esmc} across five homology-disjoint \ecoli{} lysine PTM tasks raises seed-mean AP and Recall@100 on all five tasks (Table~\ref{tab:ptm}) and improves seed-mean AP across all 20 combinations with ESM~C~6B, ESM~C~600M, ESM3~1.4B~\cite{esm3}, and ESM-2~650M~\cite{esm2} (Appendix~\ref{app:ptm}).

\paragraph{Open-source quality-controlled atlas and zero-GPU benchmark.}
To lower compute and curation barriers, the accompanying supplementary archive (and public archival release) provides two quality-controlled open resources with SHA-256 verification and standard-library audit tools (Table~\ref{tab:qc}, Appendices~\ref{app:filters} and~\ref{app:reuse}): \textbf{REPLICA-Atlas} (5.08M human Orbitrap, timsTOF, and seven-PTM reference spectra covering $>99.6\%$ of the Swiss-Prot tryptic grid) and \textbf{REPLICA-Bench} (432k aligned 18-view synthetic spectra with 98.1\% passing the 20-peak filter, 18,643 curated scans across 42,643 $\mathrm{I}/\mathrm{L}$-disjoint backbones, batch exporters, and 430,400 archived predictions for zero-GPU evaluation).

%% file: tables/matched.tex
\begin{table}[t]
\caption{Equal-exposure rendering comparison (step 192, five paired seeds) against constant-dropout baselines on the same predictor and 1,000 identities. Validation-selected \emph{REPLICA curves, $G$} attains the lowest discrepancy $G$ on 1,544 backbones and beats replay, deterministic templates, and $G$-tuned constant log-normal noise on both panels.}
\label{tab:matched}
\centering\footnotesize
\setlength{\tabcolsep}{2.4pt}
\RepTable
\begin{tabular*}{\linewidth}{@{\extracolsep{\fill}\hspace{2pt}}lrrrr@{\hspace{2pt}}}
\RepTop
\RepBand{TabHead}
\RepHead{Rendering model} & \RepHead{$R$} & \RepHead{$G$} & \RepHead{1,500} & \RepHead{4,000}\\
\RepLine
\RepBand{TabBase}
\RepHead{Measured replay} & -- & -- & 50.53 & 48.27\\
\RepBand{TabStripe}
Deterministic ($f_\theta$ only) & 0.000 & 0.1370 & 51.41 & 48.84\\
Const.-dropout additive ($G$) & 1.583 & 0.0656 & \RepValue{51.88} & 49.19\\
\RepBand{TabStripe}
Const.-dropout log-normal ($R$) & 1.034 & 0.0681 & 51.19 & \RepValue{49.44}\\
Const.-dropout log-normal ($G$) & 1.423 & 0.0628 & 51.09 & 49.12\\
\RepLine
Original REPLICA curves & 0.628 & 0.0827 & 51.23 & 49.09\\
\RepBand{TabStripe}
REPLICA curves, $R$ (spread) & \RepName{TabMS}{1.014} & 0.0667 & 51.48 & 48.98\\
\RepBand{TabFocus}
\RepValue{REPLICA curves, $G$ (selected)} & 1.225 & \RepValue{0.0621} & 51.65 & 49.22\\
\RepBottom
\end{tabular*}
\end{table}

%% file: tables/coverage.tex
\begin{table}[t]
\caption{Scaling peptide identity coverage $N$ at fixed 192 updates ($3\times3$ library and training seeds) against replay, deterministic generation, and dispersion-matched simple log-normal noise.}
\label{tab:cover}
\centering\footnotesize
\setlength{\tabcolsep}{2.4pt}
\RepTable
\begin{tabular*}{\linewidth}{@{\extracolsep{\fill}\hspace{2pt}}lrrrrr@{\hspace{2pt}}}
\RepTop
\RepBand{TabGroup}
 & & \multicolumn{2}{c}{\RepHead{Nine-species MGF}} & \multicolumn{2}{c}{\RepHead{Within study}}\\
\cmidrule(lr){3-4}\cmidrule(l){5-6}
\RepBand{TabHead}
\RepHead{Library} & \RepHead{$N$} & \RepHead{Recall} & \RepHead{Gain} & \RepHead{Recall} & \RepHead{Gain}\\
\RepLine
\RepBand{TabBase}
Measured replay & --- & 56.41 & --- & 48.23 & ---\\
\RepBand{TabStripe}
Deterministic & 4,000 & \RepValue{57.13} & $+0.72$ & 49.62 & $+1.39$\\
Const.\ log-normal ($R$) & 4,000 & 56.72 & $+0.31$ & 49.94 & $+1.72$\\
\RepLine
\RepBand{TabStripe}
REPLICA ($G$) & 1,000 & 57.06 & $+0.64$ & 48.80 & $+0.57$\\
\RepBand{TabFocus}
\RepValue{REPLICA ($G$)} & 4,000 & 56.97 & $+0.56$ & \RepValue{50.01} & \RepValue{$+1.79$}\\
\RepBottom
\end{tabular*}
\end{table}

%% file: tables/ptm.tex
\begin{table}[t]
\caption{Frozen-encoder representation transfer across five \ecoli{} lysine modification tasks (homology-disjoint splits, five paired seeds, no hand-crafted descriptors).}
\label{tab:ptm}
\centering\footnotesize
\setlength{\tabcolsep}{2.2pt}
\RepTable
\begin{tabular*}{\linewidth}{@{\extracolsep{\fill}\hspace{2pt}}lrrrr@{\hspace{2pt}}}
\RepTop
\RepBand{TabHead}
\RepHead{PTM} & \RepHead{Cand.\ K} & \RepHead{Mean AP (ESM)} & \RepHead{Mean AP (+REP)} & \RepHead{Ens.\ $\Delta$AP}\\
\RepLine
Kfu & 10,226 & 0.2718 & \RepValue{0.2999} & \RepPos{$+0.0332$}\\
\RepBand{TabFocus}
Kac & 17,208 & 0.2677 & \RepValue{0.3339} & \RepValue{$+0.0695$}\\
\RepBand{TabFocus}
Ksu & 13,567 & 0.3687 & \RepValue{0.4148} & \RepValue{$+0.0456$}\\
\RepBand{TabStripe}
Kmal & 9,517 & 0.2315 & \RepValue{0.2631} & \RepPos{$+0.0345$}\\
Kpr & 9,659 & 0.1913 & \RepValue{0.2153} & \RepPos{$+0.0253$}\\
\RepBottom
\end{tabular*}
\end{table}

%% file: tables/qc.tex
\begin{table}[t]
\caption{Quality-control audit of the open-source REPLICA-Atlas (5.08M spectra) and REPLICA-Bench (432k synthetic spectra, 18.6k scans, and 430.4k archived decisions) resources.}
\label{tab:qc}
\centering\scriptsize
\setlength{\tabcolsep}{1.8pt}
\RepTable
\begin{tabular*}{\linewidth}{@{\extracolsep{\fill}\hspace{2pt}}lrrl@{\hspace{2pt}}}
\RepTop
\RepBand{TabHead}
\RepHead{Open resource} & \RepHead{Entries} & \RepHead{QC metric} & \RepHead{Verified quality property}\\
\RepLine
Atlas: Orbitrap & 2,263,244 & \RepValue{99.7\%} grid & 87.4\% top-1 / 97.4\% top-5 retrieval\\
\RepBand{TabStripe}
Atlas: timsTOF & 2,260,207 & \RepValue{99.6\%} grid & Exact analytical \mz{}; charges $2+,3+$\\
Atlas: 7 PTMs & 560,000 & \RepPos{0.75--0.81} SA & Held-out SA; 0.85--0.87 on 3 proteases\\
\RepLine
\RepBand{TabFocus}
Bench: 8 repeats & 192,000 & \RepValue{98.1\%} $\ge$20 pk & Med.\ 44 peaks (34--56); cos 0.919\\
\RepBand{TabStripe}
Bench: 4-gen libs & 240,000 & \RepValue{93.6--94.0\%} & Donor match; $\mathrm{y}^+$ 56.6\%, $\mathrm{b}^+$ 25.9\%\\
Bench: Real scans & 18,643 & \RepPos{42,643} uniq. & $\mathrm{I}/\mathrm{L}$-disjoint; SHA-256 \& zero-GPU audit\\
\RepBottom
\end{tabular*}
\end{table}

%% file: sections/discussion.tex
\section{Conclusion}
REPLICA separates exact fragment-mass geometry and adaptable intensity prediction from an intensity-conditioned stochastic renderer calibrated on repeated measurements. Our angular distance decomposition shows why single-scan similarity can mask missing repeat variability and guides dispersion and discrepancy calibration alongside strong cross-instrument fidelity. Across complete, label-independent MGF scans, reusable profiles lift low-data \celeg{} recall by 9.19--10.17 percentage points across four source proteomes with zero target-species generator scans, beat count-matched replay under severe training scarcity, add consistent in-domain value beyond deterministic templates across ten paired seeds, achieve the highest mean recall across six matched-calibration settings (winning all five paired seeds on pooled in-domain panels), and reach 5.83--6.03 point leads at 186,880 candidates when adapted on the sequencer's target split. Combined with multi-run transfer, reranking, rescoring, and PTM ranking, our open-source 5.08M REPLICA-Atlas and 432k REPLICA-Bench suite (included in the supplementary archive for review and slated for public archival release) provide verified community infrastructure for data-efficient inverse sequence learning.

\paragraph{Scope and ethical considerations.}
All experiments reuse public, de-identified repositories (ProteomeXchange, MassIVE-KB, and UniProt) covering model organisms and cell lines without human personal identifiers. Because labels derive from database identifications, rare fragmentation modes remain less represented, and calibration tuned on one analyzer can lose benefit under uncalibrated cross-instrument shift; future work will explore equal-budget multi-generator adaptation, correlated ion dropout, and modification-specific neutral losses. Downstream biological or clinical uses should gate predicted sequences with target--decoy FDR controls.

%% file: sections/appendix.tex
\renewcommand{\thefigure}{A\arabic{figure}}
\renewcommand{\thetable}{A\arabic{table}}
\renewcommand{\theHfigure}{app.\arabic{figure}}
\renewcommand{\theHtable}{app.\arabic{table}}
\setcounter{figure}{0}
\setcounter{table}{0}
\section{Data Sources, Preprocessing, and Reference Libraries}
\label{app:filters}

\paragraph{Experimental acquisitions.}
MassIVE-KB~\cite{massivekb} provides Orbitrap pretraining spectra. Public ProteomeXchange~\cite{px} deposits supply downstream benchmarks: PXD019086~\cite{meier2021ccs} and PXD010012 provide HeLa adaptation and multi-species timsTOF data; PXD056078 supplies the two unfiltered timsTOF runs for database-search rescoring; PXD004424 supports human spectral-library retrieval; PXD032083 and PXD023921 supply modified-peptide evaluations; PXD009737, PXD004452, and PXD000865 supply LysC, GluC, and chymotrypsin transfer benchmarks; the Orbitrap species benchmark uses eight species from the nine-species corpus~\cite{deepnovo,casanovo}; and MSNet~\cite{msnetdata} supplies repeated scan pairs across seven additional species. Table~\ref{tab:design} summarizes all benchmarks and experimental controls.

\input{tables/library}

\paragraph{Proteome-scale human and modification libraries.}
In silico tryptic digestion of 20,431 human Swiss-Prot proteins~\cite{uniprot} (up to one missed cleavage, peptide lengths 7--25, fixed cysteine carbamidomethylation, precursor charges $2+$ and $3+$) yields 1,134,692 unique peptide sequences and over 99\% grid coverage per instrument profile, totaling 5,083,451 synthesized reference spectra across Orbitrap, timsTOF, and seven post-translational modification classes (Table~\ref{tab:library}).

\paragraph{Input peak lists, scan trace, and evaluation metrics.}
All primary benchmarks (the 8,324- and 1,711-scan \celeg{} splits, the 5,340-scan \ecoli{} 12-run split, and all Nine-species splits) start from complete, unannotated Mascot Generic Format (MGF) scan peak lists prior to any sequence assignment: each raw scan supplies only its precursor $(\mz{}, z)$ and full centroided peak list $\{(m_r, y_r)\}$, to which Casanovo 5.2.0~\cite{casanovo} applies identical label-blind preprocessing---retaining peaks in 50--2,500~Th above 0.01 base-peak-normalized intensity and $>2$~Da from the precursor \mz{}, requiring at least 20 surviving peaks (retaining up to the 150 tallest peaks, square-root transformed and unit-normalized in controlled 192-step runs). Database-search peptide assignments are read strictly after decoding to score predictions and never filter input peaks on complete-scan splits; separate mechanistic panels in Tables~\ref{tab:matched}, \ref{tab:cover} (within-study), and~\ref{tab:equalgen} use MaxQuant-exported fragment peak lists from PXD019086 (PEP $\le 0.01$, precursor error $\le 20$~ppm) to isolate backbone ladder behavior from co-isolated precursors. Within every benchmark, all compared arms (measured-only, replay, deterministic, and stochastic augmentation) share an identical held-out validation split for checkpoint selection (e.g., 1,609 accepted validation scans on the 8,324-scan \celeg{} split and 512 validation backbones on the 192-step splits), introducing zero differential validation labeling cost across methods. Standard full-peptide recall follows Casanovo's mass-matched sequence evaluator across accepted test scans (counting blank outputs as errors), while Table~\ref{tab:coverdetail} also reports $\mathrm{I}/\mathrm{L}$-merged exact token recall side by side; amino-acid precision and recall divide matched residues by predicted and reference residue counts. Including all raw scans below the 20-peak filter in the denominator on the 1,000-input ten-seed benchmark similarly raises end-to-end raw-input recall from 17.57\% to 19.45\%.

\paragraph{Inspectable renderer parameters and scale stability.}
To estimate an acquisition profile, scans of identical $(\text{sequence}, z)$ precursors with at least two repeats are grouped, observed $\mathrm{b}/\mathrm{y}$ peaks are base-peak normalized, and slots are partitioned by mean repeat relative intensity into eight log-spaced knots; within each bin, $q_s$ records the empirical detection fraction across repeats and $c_s$ records the within-precursor standard deviation of log intensities among detected peaks, linearly interpolated and clipped to $[0.05, 1]$ and $[0.05, 3]$ (Table~\ref{tab:knots}). Fitted on 3,001 HeLa timsTOF repeat groups ($g=1$), the profile pairs these curves with a Poisson background rate of $0.101$ peaks per $100$~Da (exponential scale $0.051$), $8$-ppm Gaussian \mz{} jitter, and a $0.06$ relative intensity cutoff ($0.03$ in Table~\ref{tab:nested} and \texttt{code/simulate.py}, where quantized normalized amplitudes $(q_8/255)^2 \in [0, 1]$ map directly onto the knot domain with tight consistency across $2+$ and $3+$ precursors: $89.2\%$ vs.\ $91.6\%$ of valid slots lie in $<0.02$, $7.1\%$ vs.\ $5.6\%$ in $[0.02, 0.20)$, and $3.7\%$ vs.\ $2.7\%$ in $\ge 0.20$).

\begin{table}[t]
\caption{Empirical HeLa timsTOF observation curves ($n=3{,}001$ repeat precursor groups) across eight log-spaced relative-intensity knots.}
\label{tab:knots}
\centering\footnotesize
\setlength{\tabcolsep}{2.5pt}
\RepTable
\begin{tabular*}{\linewidth}{@{\extracolsep{\fill}\hspace{2pt}}lrrrrrrrr@{\hspace{2pt}}}
\RepTop
\RepBand{TabHead}
\RepHead{Parameter} & \RepHead{K1} & \RepHead{K2} & \RepHead{K3} & \RepHead{K4} & \RepHead{K5} & \RepHead{K6} & \RepHead{K7} & \RepHead{K8}\\
\RepLine
Intensity knot $\tilde I$ & .012 & .037 & .067 & .110 & .172 & .268 & .439 & .775\\
\RepBand{TabStripe}
Survival $q_s(\tilde I)$ & .667 & .667 & .750 & .938 & 1.00 & 1.00 & 1.00 & 1.00\\
Log-noise $c_s(\tilde I)$ & 1.101 & .665 & .550 & .484 & .396 & .297 & .245 & .176\\
\RepBottom
\end{tabular*}
\end{table}

\section{Fragment and Replicate Fidelity Diagnostics}
\label{app:point}
\input{tables/fidelity}

\begin{figure}[t]
\centering
\includegraphics[width=\linewidth]{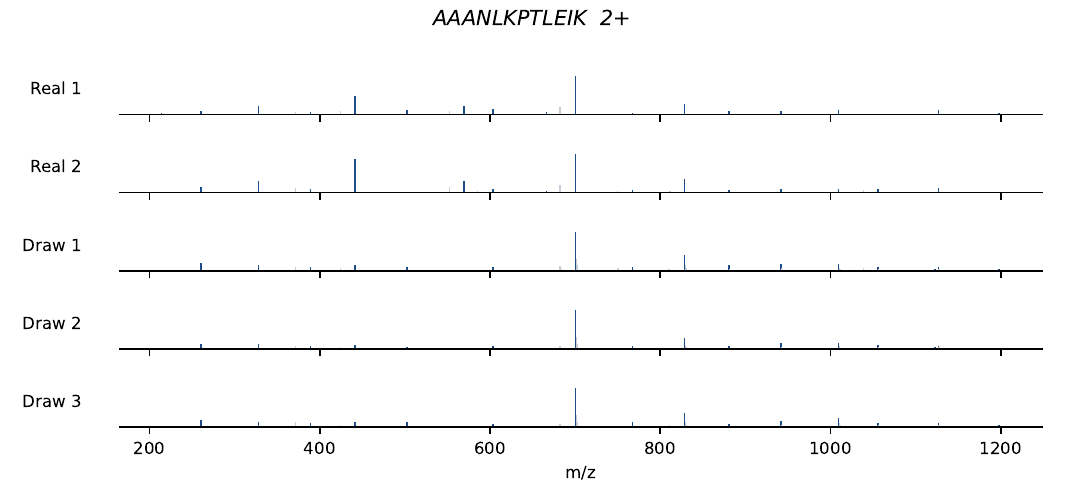}
\caption{Two repeated experimental measurements and three stochastic REPLICA draws for \texttt{AAANLKPTLEIK}$^{2+}$. Blue sticks match theoretical $\mathrm{b}/\mathrm{y}$ ions within 0.05~Th; stochastic draws capture persistent dominant cleavages alongside intermittent weak-ion dropout.}
\Description{Two measured spectra and three stochastic REPLICA draws showing shared dominant fragment ions alongside realistic variation in weak fragment survival and background peaks.}
\label{fig:repeats}
\end{figure}

\paragraph{Cross-instrument point fidelity.}
Table~\ref{tab:transfer} reports median matched-ion SA, Pearson $r$, and Spearman $\rho$ across all eight leave-one-species-out Orbitrap species and six held-out timsTOF acquisitions, retaining zeros for absent theoretical $\mathrm{b}/\mathrm{y}$ slots. Prosit and AlphaPeptDeep are evaluated at the collision energy maximizing median SA on each benchmark, while MS2PIP uses its dedicated HCD and timsTOF2024 models. REPLICA achieves the highest median SA and Pearson $r$ in every row, closely approaching the empirical agreement observed between independent real repeats.

\begin{table}[t]
\caption{Median anchor similarity gap between eight stochastic REPLICA draws and a second real experimental repeat scored against a shared real anchor ($n=300$ held-out peptide--charge groups per species).}
\label{tab:gap}
\centering\small
\RepTable
\begin{tabular*}{\linewidth}{@{\extracolsep{\fill}\hspace{3pt}}llrr@{\hspace{3pt}}}
\RepTop
\RepBand{TabHead}
\RepHead{Species} & \RepHead{Metric} & \RepHead{Gap} & \RepHead{95\% CI}\\
\RepLine
\celeg{} & SA & \RepNeg{$-0.030$} & $[-0.035,-0.016]$\\
\RepBand{TabStripe}
 & Pearson $r$ & \RepNeg{$-0.017$} & $[-0.026,-0.008]$\\
 & Spearman $\rho$ & \RepPos{$+0.001$} & $[-0.013,+0.010]$\\
\RepBand{TabStripe}
\ecoli{} & SA & \RepNeg{$-0.008$} & $[-0.025,+0.005]$\\
 & Pearson $r$ & \RepNeg{$-0.004$} & $[-0.013,+0.001]$\\
\RepBand{TabStripe}
 & Spearman $\rho$ & \RepPos{$+0.012$} & $[+0.001,+0.032]$\\
\RepBottom
\end{tabular*}
\end{table}

\begin{figure}[t]
\centering
\includegraphics[width=\linewidth]{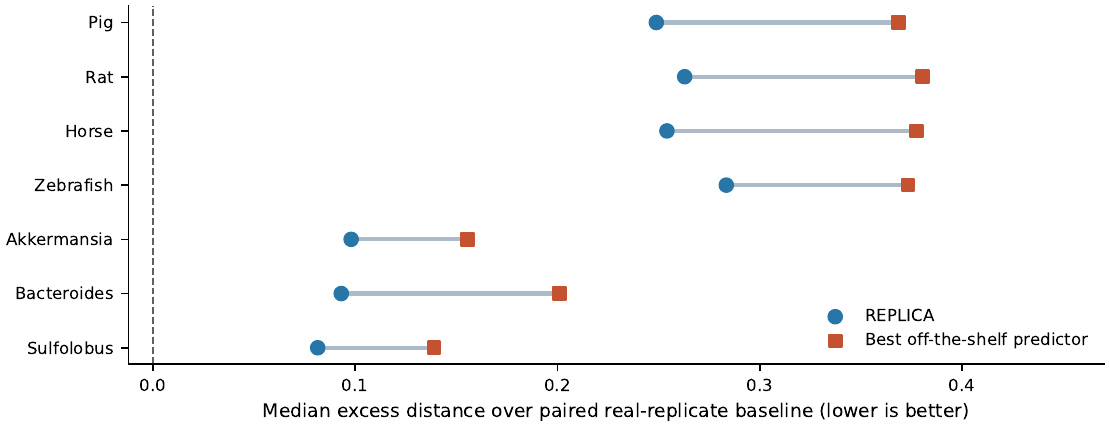}
\caption{Full-spectrum excess distance relative to real experimental repeats across 61,817 pairs from seven MSNet species. REPLICA lies closest to the real-repeat reference in every species.}
\Description{Comparison of excess Euclidean distance over real repeats across seven MSNet species showing REPLICA closest to the zero real-repeat reference in every species.}
\label{fig:msnet}
\end{figure}

\paragraph{Replicate anchor gaps and seven-species MSNet distance.}
Figure~\ref{fig:repeats} illustrates how tall shared fragments govern cosine similarity while stochastic survival shapes weaker ladder peaks. On 300 held-out repeat pairs per species (Table~\ref{tab:gap}), generated draws closely approach real-repeat similarity against a common anchor scan. Across 61,817 full-spectrum pairs from seven MSNet species under unit-normalized square-root 1-Th binning ($d(x,y)=\sqrt{2-2\cos(x,y)}$), REPLICA also achieves the smallest median excess distance above real repeats in all seven species (0.082--0.283; Figure~\ref{fig:msnet}).

\section{Multi-Seed Stochastic Ablations and Exposure Controls}
\label{app:seeds}

\begin{figure}[t]
\centering
\includegraphics[width=\linewidth]{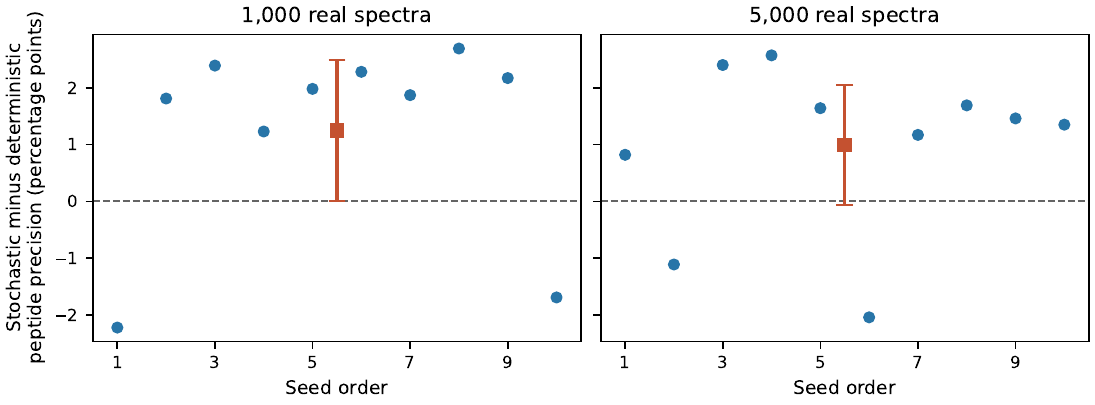}
\caption{Seed-paired stochastic rendering effects across the ten seeds of Table~\ref{tab:seeds}; squares and bars indicate mean gains and paired 95\% confidence intervals (Casanovo evaluation logs label full-peptide recall over accepted test scans as \emph{Peptide Precision}, shown on the vertical axis).}
\Description{Paired differences across ten seeds showing positive gains from stochastic rendering at 1,000 and 5,000 measured spectra.}
\label{fig:seeds}
\end{figure}

\paragraph{Paired ten-seed design.}
Within each measured budget (1,000 or 5,000 inputs), all four arms in Table~\ref{tab:ablation} share identical random seeds, stopping criteria, real timsTOF validation sets, and a 150,000-peptide candidate pool (yielding 149,674, 149,589, and 149,689 usable spectra for Koina's \path{Prosit_2023_intensity_timsTOF}~\cite{koina}, deterministic REPLICA, and sampled REPLICA). Seed-paired differences are reported in Table~\ref{tab:seeds} and Figure~\ref{fig:seeds}. Across the ten seeds, sampled REPLICA outperforms measured-only training in all ten runs at both budgets and outperforms deterministic REPLICA in eight of ten runs at each budget, while increasing residue-level precision by 1.28 and 1.41~pp (paired intervals in Figure~\ref{fig:seeds}).

\begin{table}[t]
\caption{Seed-paired full-peptide recall differences (pp) across all ten seeds in Table~\ref{tab:ablation}. \emph{Sampling} compares sampled vs.\ deterministic REPLICA; \emph{Full} compares sampled REPLICA vs.\ measured-only training.}
\centering\small
\label{tab:seeds}
\RepTable
\begin{tabular*}{\linewidth}{@{\extracolsep{\fill}\hspace{3pt}}rrrrr@{\hspace{3pt}}}
\RepTop
\RepBand{RepBlue!7}
 & \multicolumn{2}{c}{\RepHead{1,000 measured}} & \multicolumn{2}{c}{\RepHead{5,000 measured}}\\
\cmidrule(lr){2-3}\cmidrule(lr){4-5}
\RepBand{TabHead}
\RepHead{Seed} & \RepHead{Sampling} & \RepHead{Full} & \RepHead{Sampling} & \RepHead{Full}\\
\RepLine
454 & +1.98 & \RepPos{+3.74} & +1.64 & \RepPos{+1.52}\\
\RepBand{TabStripe}
1234 & +1.87 & \RepPos{+2.69} & +1.17 & \RepPos{+0.82}\\
777 & +2.28 & \RepPos{+4.50} & \RepNeg{$-$2.04} & \RepPos{+0.76}\\
\RepBand{TabStripe}
2024 & +2.69 & \RepPos{+3.33} & +1.69 & \RepPos{+2.63}\\
31337 & \RepNeg{$-$1.69} & \RepPos{+1.29} & +1.35 & \RepPos{+1.41}\\
\RepBand{TabStripe}
7 & \RepNeg{$-$2.22} & \RepPos{+0.41} & +0.82 & \RepPos{+2.98}\\
13 & +1.81 & \RepPos{+5.03} & \RepNeg{$-$1.11} & \RepPos{+3.27}\\
\RepBand{TabStripe}
42 & +2.39 & \RepPos{+3.38} & +2.40 & \RepPos{+2.22}\\
99 & +1.23 & \RepPos{+3.33} & +2.57 & \RepPos{+3.27}\\
\RepBand{TabStripe}
2718 & +2.17 & \RepPos{+5.15} & +1.46 & \RepPos{+4.97}\\
\RepBottom
\end{tabular*}
\end{table}

\input{tables/nested}

\begin{table}[t]
\caption{Fixed-exposure mixture control on 8,324 accepted \celeg{} test spectra. Every training arm processes 10,948 rows per epoch.}
\label{tab:exposure}
\centering\small
\RepTable
\begin{tabular*}{\linewidth}{@{\extracolsep{\fill}\hspace{3pt}}rcrrr@{\hspace{3pt}}}
\RepTop
\RepBand{TabHead}
\RepHead{Inputs} & \RepHead{Ratio} & \RepHead{Generated} & \RepHead{Measured} & \RepHead{Recall (\%)}\\
\RepLine
\RepBand{TabBase}
100 & \RepHead{Replay} & 0 & 10,948 & 26.09\\
\RepBand{TabStripe}
 & $5:1$ & 9,123 & 1,825 & 33.15\\
 & $2:1$ & 7,299 & 3,649 & 32.74\\
\RepBand{TabStripe}
 & $1:1$ & 5,474 & 5,474 & 33.01\\
\RepLine
\RepBand{TabBase}
250 & \RepHead{Replay} & 0 & 10,948 & 26.86\\
\RepBand{TabStripe}
 & $5:1$ & 9,123 & 1,825 & 34.01\\
 & $2:1$ & 7,299 & 3,649 & 33.96\\
\RepBand{TabStripe}
 & $1:1$ & 5,474 & 5,474 & 34.26\\
\RepBottom
\end{tabular*}
\end{table}

\paragraph{Low-input replay and fixed-epoch-size controls.}
Nested cohorts of 100 and 250 measured inputs yield 64 and 162 accepted spectra. Augmenting with nested \emph{Drosophila} libraries of 5,474, 27,933, and 65,360 eligible synthetic spectra raises recall progressively from 31.82\% to 33.12\% and 34.27\% at 100 inputs (2,853 correct peptides vs.\ 1,880 for measured-only and 2,139 for 65,424-row replay) and from 32.82\% to 34.26\% and 34.43\% at 250 inputs (2,866 vs.\ 2,221 measured-only and 2,231 replay). Holding epoch size constant at 10,948 rows across $5{:}1$, $2{:}1$, and $1{:}1$ synthetic-to-measured mixtures (Table~\ref{tab:exposure}) yields 6.65--7.40~pp improvements over replay across all mixture settings.

\subsection{Cross-proteome source invariance}
\label{app:source}

\begin{table}[t]
\caption{Cross-proteome synthetic augmentation on the 8,324-spectrum \celeg{} split with 1,000 measured inputs. Gains report paired mean $\pm$ SD across seeds 7, 13, and 42.}
\label{tab:source}
\centering\small
\RepTable
\begin{tabular*}{\linewidth}{@{\extracolsep{\fill}\hspace{3pt}}lrrrr@{\hspace{3pt}}}
\RepTop
\RepBand{TabHead}
\RepHead{Source} & \RepHead{Usable} & \RepHead{Backbones} & \RepHead{Recall} & \RepHead{Gain (pp)}\\
\RepLine
\RepBand{TabBase}
Measured only & --- & --- & 27.43 & ---\\
\RepBand{TabStripe}
\celeg{} & 116,984 & 110,015 & 36.62 & \RepPos{$+9.19\pm2.03$}\\
\emph{Brugia} & 114,213 & 106,424 & 37.23 & \RepPos{$+9.80\pm1.48$}\\
\RepBand{TabStripe}
\emph{Drosophila} & 117,232 & 111,011 & \RepValue{37.60} & \RepValue{$+10.17\pm1.87$}\\
\emph{Arabidopsis} & 117,980 & 112,218 & 36.77 & \RepPos{$+9.34\pm0.71$}\\
\RepBottom
\end{tabular*}
\end{table}

Drawing 150,000 candidate peptide--charge pairs separately from \celeg{}, \emph{Brugia}, \emph{Drosophila}, and \emph{Arabidopsis}, with zero backbone overlap across measured splits, produces 114,213--117,980 usable synthetic spectra covering over 106,000 distinct backbones per proteome and yields consistent gains across all four organisms (Table~\ref{tab:source}).

\section{Shared-Renderer Comparisons and Nested Scaling}
\label{app:nested}

\paragraph{Isolating predictor quality under a shared renderer.}
Intersecting 50,704 eligible synthetic rows across deterministic Prosit (32.23\% recall), stochastic-rendered Prosit (33.04\%), and stochastic-rendered REPLICA (36.82\%) isolates both the benefit of REPLICA's stochastic renderer on an external predictor and the 3.78~pp advantage of REPLICA's intensity predictions. Intersecting eligible candidates across all four predictors at a common 6\% threshold (24,290 shared synthetic spectra covering 23,719 disjoint backbones combined with 610 accepted measurements, collision energy 35 chosen to maximize SA for Prosit and AlphaPeptDeep), REPLICA reaches 36.28\% versus 34.33\% for MS2PIP ($+1.95$~pp), 33.78\% for AlphaPeptDeep, 33.25\% for Prosit, and 28.60\% for measured-only training.

\paragraph{Nested library scaling at a common 3\% cutoff.}
Table~\ref{tab:nested} evaluates exact prefix-nested libraries of 43,841 and 186,880 shared peptide--charge candidates (covering 185,477 distinct backbones) rendered at an identical 3\% threshold across all four generators. Expanding the library raises target-adapted REPLICA recall by 1.60~pp at 1,000 inputs and 2.68~pp at 5,000 inputs, whereas pretrained external generators stagnate or decline in five of six comparisons. At 186,880 candidates, REPLICA recovers 3,185 versus 2,700 correct peptides for AlphaPeptDeep at 1,000 inputs ($+5.83$~pp) and 3,437 versus 2,935 for Prosit at 5,000 inputs ($+6.03$~pp), alongside higher residue-level precision and recall; all four spectrum-bootstrap contrasts exclude zero by wide margins.

\section{Multi-Run Generalization}
\label{app:external}

\begin{table}[t]
\caption{Full-peptide recall (\%) across 5,340 test spectra from 12 held-out \ecoli{} runs.}
\label{tab:coli}
\centering\small
\RepTable
\begin{tabular*}{\linewidth}{@{\extracolsep{\fill}\hspace{3pt}}rrrrrrr@{\hspace{3pt}}}
\RepTop
\RepBand{TabHead}
\RepHead{Real} & \RepHead{Only real} & \RepHead{10k} & \RepHead{50k} & \RepHead{117k} & \RepHead{500k} & \RepHead{Replay}\\
\RepLine
100 & 18.75 & 24.72 & \RepValue{25.39} & 25.30 & 25.02 & \textcolor{TabRef}{24.12}\\
\RepBand{TabStripe}
250 & 24.25 & 25.07 & 25.82 & 27.55 & \RepValue{27.68} & \textcolor{TabRef}{26.22}\\
1,000 & 28.43 & 28.61 & 29.72 & 28.48 & \RepValue{30.49} & \textcolor{TabRef}{28.73}\\
\RepBottom
\end{tabular*}
\end{table}

Across 12 held-out \ecoli{} runs (5,340 accepted test spectra; Table~\ref{tab:coli}), REPLICA improves recall at every budget and exceeds count-matched 500k replay across all three measured input sizes. On the 3,997 test spectra whose recorded precursor agrees with the reference sequence within 20~ppm, REPLICA reaches 33.02\%, 36.13\%, and 39.93\% versus 25.02\%, 32.32\%, and 37.93\% for measured-only training and 32.12\%, 34.95\%, and 38.30\% for replay.

\section{Database-Search Rescoring and Library Retrieval}
\label{app:search}

Sage 0.14.6~\cite{sage} searched two complete unfiltered PXD056078 timsTOF runs (acquisitions 14 and 9) against \emph{Flavobacterium johnsoniae} UniProt target--decoy sequences (fixed CAM, variable methionine oxidation, up to two missed tryptic cleavages, charges 2--4, 20~ppm tolerances, top-five candidates per scan). On ambiguous scans where the rank-1 matched-peak margin is at most two, each generator supplies one within-scan predicted-intensity margin alongside 31 Sage features for three-fold scan-grouped mokapot 0.10~\cite{mokapot} rescoring at 1\% target--decoy FDR. REPLICA yields the largest gains on both runs: 342 and 393 additional PSMs and 89 and 108 unique peptide forms, exceeding Prosit (321 PSMs and 76 forms on run 14), MS2PIP (311 PSMs on run 9), and AlphaPeptDeep (98 peptide forms on run 9; Figure~\ref{fig:utility}c,d). Querying 4,000 held-out PXD004424 human Orbitrap spectra against our 2.26M human Orbitrap library within a $\pm 0.02$~Da precursor window via 0.05-Th binned cosine ranks the true peptide first for 87.4\% and within the top five for 97.4\% of covered queries.

\section{Post-Translational Modifications and Non-Tryptic Proteases}
\label{app:mods}

Adapting $f_\theta$ on backbone-disjoint modified peptides yields median matched-ion SA of 0.81 for oxidation, 0.78 for deamidation, 0.76 for phosphorylation, and 0.75 for acetylation across 3,000 held-out peptides per class. Adapting $f_\theta$ to three non-tryptic proteases on 400 backbone-disjoint Orbitrap spectra per enzyme similarly raises matched-ion SA from 0.769 to 0.865 for LysC, 0.727 to 0.872 for GluC, and 0.802 to 0.852 for chymotrypsin.

\input{sections/calibration}
\input{sections/cross_protocol}
\input{sections/coverage_protocol}
\input{sections/rerank_protocol}
\input{sections/species}
\clearpage
\input{sections/census}
\input{sections/ptm_appendix}
\clearpage
\input{tables/design}

\section{Open-Source Synthetic Atlas and Community Benchmark (REPLICA-Bench)}
\label{app:reuse}

\begin{table*}[t]
\caption{REPLICA-Bench matched-calibration four-generator evaluation (five paired seeds per row, 192 updates, frozen base predictors calibrated on the same 610 or 3,023 target scans). The last two columns report REPLICA's gain (pp) over measurement replay and over the strongest external generator in each row.}
\label{tab:reuse}
\centering\small
\RepTable
\begin{tabular*}{\linewidth}{@{\extracolsep{\fill}\hspace{2pt}}lrrrrrrrrr@{\hspace{2pt}}}
\RepTop
\RepBand{TabHead}
\RepHead{Test panel} & \RepHead{Spectra} & \RepHead{Budget} & \RepHead{Replay} & \RepHead{APD} & \RepHead{MS2PIP} & \RepHead{Prosit} & \RepHead{REPLICA} & \RepHead{vs.\ replay} & \RepHead{vs.\ external}\\
\RepLine
Yeast & 2,000 & 610 & 37.76 & 38.93 & 38.78 & 38.86 & \RepValue{39.14} & \RepPos{$+1.38$} & \RepPos{$+0.21$}\\
\RepBand{TabStripe}
 & 2,000 & 3,023 & 40.43 & 40.42 & 40.45 & 40.45 & \RepValue{40.89} & \RepPos{$+0.46$} & \RepPos{$+0.44$}\\
\emph{Drosophila} & 2,000 & 610 & 41.68 & 42.81 & 42.96 & 42.85 & \RepValue{43.14} & \RepPos{$+1.46$} & \RepPos{$+0.18$}\\
\RepBand{TabStripe}
 & 2,000 & 3,023 & 44.33 & 44.55 & 44.52 & 44.67 & \RepValue{45.02} & \RepPos{$+0.69$} & \RepPos{$+0.35$}\\
\RepLine
\RepBand{TabFocus}
\RepHead{Pooled assigned} & 8,000 & --- & 41.05 & 41.68 & 41.68 & 41.71 & \RepValue{42.05} & \RepValue{$+1.00$} & \RepValue{$+0.34$}\\
\RepLine
Nine-species MGF & 4,608 & 610 & 67.26 & 66.43 & 66.55 & 66.56 & \RepValue{66.71} & $-0.56$ & \RepPos{$+0.15$}\\
\RepBand{TabStripe}
 & 4,608 & 3,023 & 66.32 & 66.09 & 66.19 & 66.10 & \RepValue{66.35} & \RepPos{$+0.03$} & \RepPos{$+0.15$}\\
\RepBottom
\end{tabular*}
\end{table*}

To lower computational and data-engineering barriers for the research community, the accompanying anonymous supplementary archive (with permanent archival DOI/repository links prepared for publication) provides both \textbf{REPLICA-Atlas} (5,083,451 pre-rendered human Orbitrap, timsTOF, and seven-PTM reference spectra in Table~\ref{tab:library}) and \textbf{REPLICA-Bench}, a self-contained generator and sequencing benchmark packaging 432,000 synthetic spectra across 24,000 HeLa peptide--charge identities (18 aligned views per peptide, including eight stochastic repeats for dispersion auditing and controlled libraries across Prosit, AlphaPeptDeep, MS2PIP, and REPLICA), 18,643 processed experimental scans across training, development, and twelve test panels (42,643 $\mathrm{I}/\mathrm{L}$-disjoint backbones total), deterministic batch exporters (\texttt{code/batches.py}), upstream permissive data-license documentation (\texttt{SOURCES.md}), SHA-256 checksum manifests, and zero-dependency standard-library Python evaluators (\texttt{code/augment.py} and \texttt{training/verify.py}).

In the matched-calibration protocol (Table~\ref{tab:reuse}), all four base predictors are held frozen and calibrated on the exact same 610 or 3,023 target scans, sharing donor intensity distributions, batch positions, validation rules (steps 48, 96, or 192), and five paired seeds (7, 13, 42, 101, and 202). REPLICA ranks first among all four generators in all six rows. Because the four Yeast and \emph{Drosophila} settings each contain exactly 2,000 test spectra, micro-averaging and equal-panel macro-averaging coincide identically at 8,000 paired spectrum evaluations per seed (40,000 cumulative decisions per arm across the five seeds). Treating the five independent training seeds as the statistical unit of analysis ($t$-distribution with four degrees of freedom on seed-level pooled recall differences, avoiding spectrum-level pseudo-replication), REPLICA beats every comparator in all five seeds on the pooled in-domain panels, exceeding replay by $+1.00$~pp ($95\%$ $t$-CI $[+0.91, +1.09]$), Prosit by $+0.34$~pp ($[+0.20, +0.48]$), MS2PIP by $+0.37$~pp ($[+0.15, +0.59]$), and AlphaPeptDeep by $+0.37$~pp ($[+0.08, +0.66]$). On the cross-instrument Orbitrap Nine-species complete-MGF benchmark (4,608 spectra across nine species), timsTOF-calibrated augmentation trails replay at 610 scans ($-0.56$~pp, $t$-CI $[-0.77, -0.34]$) and closely matches replay at 3,023 scans ($+0.03$~pp, $[-0.33, +0.38]$), while leading the strongest external generator by $+0.15$~pp ($[-0.05, +0.34]$ vs.\ Prosit; $+0.28$~pp $[+0.02, +0.56]$ vs.\ AlphaPeptDeep with 5/5 seeds positive) at 610 scans and $+0.15$~pp ($[-0.12, +0.42]$ vs.\ MS2PIP; $+0.24$~pp vs.\ Prosit with 5/5 seeds positive) at 3,023 scans. Researchers with a new generator can export identical batch schedules via \texttt{code/batches.py}, swap in their rendered spectra without altering sequence selection or optimization budgets, or run zero-GPU error-correction audits directly against our archived model predictions.

%% file: tables/library.tex
\begin{table}[hb]
\caption{Reference libraries generated from a human digest. Counts refer to spectra. A sequence can yield several spectra through charge, profile or modification.}
\label{tab:library}
\centering\small
\RepTable
\begin{tabular*}{\linewidth}{@{\extracolsep{\fill}\hspace{3pt}}llr@{\hspace{3pt}}}
\RepTop
\RepBand{TabHead}
\RepHead{Profile} & \RepHead{Peptide selection} & \RepHead{Entries}\\
\RepLine
Orbitrap & Fixed CAM only & 2,263,244\\
\RepBand{TabStripe}
timsTOF & Fixed CAM only & 2,260,207\\
Orbitrap & Seven modification classes & 560,000\\
\RepLine
\RepBand{TabFocus}
\multicolumn{2}{@{}l}{Total} & \RepValue{5,083,451}\\
\RepBottom
\end{tabular*}
\end{table}

We digested 20,431 human Swiss-Prot proteins~\cite{uniprot} in silico with trypsin, allowing one missed cleavage and retaining peptides of length 7--25 with fixed carbamidomethyl cysteine (CAM). The 1,134,692 distinct sequences yield up to 2,269,384 entries per instrument at charges 2 and 3. Each profile covers more than 99\% of this grid (Table~\ref{tab:library}). Seven additional modification classes contribute 80,000 spectra each. Four have class-level fidelity estimates (Appendix~\ref{app:mods}).

%% file: tables/fidelity.tex
\begin{table*}[t]
\centering
\caption{Median spectral angle, Pearson correlation, and Spearman rank correlation on matched b/y ions before rendering. Orbitrap holds out one species at a time ($\mathrm{I}/\mathrm{L}$-disjoint) and evaluates 60 randomly sampled held-out test peptides per model alongside 400 separate real-repeat pairs; timsTOF acquisitions share identical held-out peptide--charge pairs across all columns. Bold marks the highest predictor SA in each row.}
\label{tab:transfer}
\scriptsize
\setlength{\tabcolsep}{1.2pt}
\RepTable
\begin{tabular*}{\linewidth}{@{\extracolsep{\fill}\hspace{3pt}}l *{15}{c} @{\hspace{3pt}}}
\RepTop
\RepBand{RepBlue!7}
 & \multicolumn{3}{c}{\textcolor{ProBlue}{\rule{5pt}{5pt}}\enspace\RepName{TabProsit}{Prosit}} & \multicolumn{3}{c}{\textcolor{APDClay}{\rule{5pt}{5pt}}\enspace\RepName{TabAPD}{AlphaPeptDeep}} & \multicolumn{3}{c}{\textcolor{MSPTeal}{\rule{5pt}{5pt}}\enspace\RepName{TabMS}{MS2PIP}} & \multicolumn{3}{c}{\textcolor{RepBlue}{\rule{5pt}{5pt}}\enspace\RepName{RepBlue}{REPLICA}} & \multicolumn{3}{c}{\textcolor{RefGray}{\rule{5pt}{5pt}}\enspace\RepName{TabRef}{Real/real}}\\
\cmidrule(lr){2-4}\cmidrule(lr){5-7}\cmidrule(lr){8-10}\cmidrule(lr){11-13}\cmidrule(lr){14-16}
\RepBand{TabHead}
\RepHead{Species} & \RepName{TabProsit}{SA} & \RepName{TabProsit}{$r$} & \RepName{TabProsit}{$\rho$} & \RepName{TabAPD}{SA} & \RepName{TabAPD}{$r$} & \RepName{TabAPD}{$\rho$} & \RepName{TabMS}{SA} & \RepName{TabMS}{$r$} & \RepName{TabMS}{$\rho$} & \RepName{RepBlue}{SA} & \RepName{RepBlue}{$r$} & \RepName{RepBlue}{$\rho$} & \RepName{TabRef}{SA} & \RepName{TabRef}{$r$} & \RepName{TabRef}{$\rho$}\\
\RepLine
\RepBand{TabGroup}
\multicolumn{16}{l}{\RepName{TabMS}{Orbitrap, leave-one-species-out}}\\
Human & \textcolor{TabProsit}{0.506} & 0.691 & 0.413 & \textcolor{TabAPD}{0.573} & 0.774 & 0.451 & \textcolor{TabMS}{0.502} & 0.684 & 0.429 & \textcolor{RepBlue}{\RepValue{0.730}} & 0.910 & 0.527 & \textcolor{TabRef}{0.790} & 0.941 & 0.741\\
\RepBand{TabStripe}
Mouse & \textcolor{TabProsit}{0.683} & 0.858 & 0.679 & \textcolor{TabAPD}{0.683} & 0.848 & 0.646 & \textcolor{TabMS}{0.665} & 0.838 & 0.685 & \textcolor{RepBlue}{\RepValue{0.797}} & 0.943 & 0.696 & \textcolor{TabRef}{0.833} & 0.960 & 0.863\\
Honeybee & \textcolor{TabProsit}{0.632} & 0.824 & 0.700 & \textcolor{TabAPD}{0.660} & 0.850 & 0.648 & \textcolor{TabMS}{0.568} & 0.745 & 0.735 & \textcolor{RepBlue}{\RepValue{0.770}} & 0.921 & 0.731 & \textcolor{TabRef}{0.907} & 0.987 & 0.897\\
\RepBand{TabStripe}
Tomato & \textcolor{TabProsit}{0.709} & 0.875 & 0.786 & \textcolor{TabAPD}{0.686} & 0.857 & 0.742 & \textcolor{TabMS}{0.653} & 0.813 & 0.749 & \textcolor{RepBlue}{\RepValue{0.812}} & 0.948 & 0.779 & \textcolor{TabRef}{0.897} & 0.985 & 0.874\\
Yeast & \textcolor{TabProsit}{0.751} & 0.910 & 0.738 & \textcolor{TabAPD}{0.758} & 0.919 & 0.671 & \textcolor{TabMS}{0.660} & 0.837 & 0.728 & \textcolor{RepBlue}{\RepValue{0.847}} & 0.967 & 0.716 & \textcolor{TabRef}{0.837} & 0.960 & 0.812\\
\RepBand{TabStripe}
Clostridia & \textcolor{TabProsit}{0.583} & 0.759 & 0.620 & \textcolor{TabAPD}{0.632} & 0.816 & 0.586 & \textcolor{TabMS}{0.643} & 0.821 & 0.603 & \textcolor{RepBlue}{\RepValue{0.662}} & 0.843 & 0.588 & \textcolor{TabRef}{0.798} & 0.941 & 0.844\\
\emph{M. mazei} & \textcolor{TabProsit}{0.589} & 0.772 & 0.661 & \textcolor{TabAPD}{0.615} & 0.780 & 0.662 & \textcolor{TabMS}{0.562} & 0.743 & 0.662 & \textcolor{RepBlue}{\RepValue{0.799}} & 0.943 & 0.722 & \textcolor{TabRef}{0.849} & 0.968 & 0.841\\
\RepBand{TabStripe}
Rice bean & \textcolor{TabProsit}{0.662} & 0.839 & 0.654 & \textcolor{TabAPD}{0.715} & 0.888 & 0.636 & \textcolor{TabMS}{0.602} & 0.767 & 0.754 & \textcolor{RepBlue}{\RepValue{0.827}} & 0.957 & 0.748 & \textcolor{TabRef}{0.914} & 0.990 & 0.880\\
\RepLine
\RepBand{TabGroup}
\multicolumn{16}{l}{\RepName{TabMS}{timsTOF, HeLa-adapted model, held-out acquisitions}}\\
\emph{C. elegans} & \textcolor{TabProsit}{0.615} & 0.793 & 0.576 & \textcolor{TabAPD}{0.603} & 0.783 & 0.584 & \textcolor{TabMS}{0.620} & 0.803 & 0.750 & \textcolor{RepBlue}{\RepValue{0.724}} & 0.894 & 0.709 & \textcolor{TabRef}{0.745} & 0.909 & 0.819\\
\RepBand{TabStripe}
\emph{E. coli}, trypsin & \textcolor{TabProsit}{0.656} & 0.835 & 0.617 & \textcolor{TabAPD}{0.642} & 0.826 & 0.623 & \textcolor{TabMS}{0.671} & 0.848 & 0.730 & \textcolor{RepBlue}{\RepValue{0.755}} & 0.917 & 0.691 & \textcolor{TabRef}{0.765} & 0.921 & 0.818\\
\emph{E. coli}, LysC & \textcolor{TabProsit}{0.562} & 0.742 & 0.539 & \textcolor{TabAPD}{0.542} & 0.716 & 0.541 & \textcolor{TabMS}{0.596} & 0.779 & 0.718 & \textcolor{RepBlue}{\RepValue{0.729}} & 0.898 & 0.690 & \textcolor{TabRef}{0.730} & 0.896 & 0.795\\
\RepBand{TabStripe}
\emph{E. coli}, LysN & \textcolor{TabProsit}{0.501} & 0.662 & 0.461 & \textcolor{TabAPD}{0.481} & 0.630 & 0.509 & \textcolor{TabMS}{0.551} & 0.727 & 0.691 & \textcolor{RepBlue}{\RepValue{0.728}} & 0.897 & 0.693 & \textcolor{TabRef}{0.700} & 0.877 & 0.763\\
\emph{S. cerevisiae} & \textcolor{TabProsit}{0.665} & 0.840 & 0.643 & \textcolor{TabAPD}{0.654} & 0.831 & 0.638 & \textcolor{TabMS}{0.655} & 0.828 & 0.767 & \textcolor{RepBlue}{\RepValue{0.762}} & 0.922 & 0.734 & \textcolor{TabRef}{0.767} & 0.924 & 0.835\\
\RepBand{TabStripe}
\emph{D. melanogaster} & \textcolor{TabProsit}{0.658} & 0.837 & 0.643 & \textcolor{TabAPD}{0.682} & 0.858 & 0.639 & \textcolor{TabMS}{0.662} & 0.838 & 0.763 & \textcolor{RepBlue}{\RepValue{0.755}} & 0.915 & 0.719 & \textcolor{TabRef}{0.785} & 0.934 & 0.857\\
\RepBottom
\end{tabular*}
\end{table*}

%% file: tables/nested.tex
\begin{table*}[t]
\caption{Synthetic scaling across nested \celeg{} libraries at a common 3\% rendering threshold on 8,324 accepted test spectra. The 43,841-spectrum library is an exact prefix of the 186,880-spectrum library across all four generators. $\Delta$ gives the change in full-peptide recall (pp) when scaling from 43,841 to 186,880 candidates; AA denotes residue-level accuracy (\%).}
\centering\small
\label{tab:nested}
\RepTable
\begin{tabular*}{\linewidth}{@{\extracolsep{\fill}\hspace{3pt}}rrlrrrrr@{\hspace{3pt}}}
\RepTop
\RepBand{TabHead}
\RepHead{Generated} & \RepHead{Measured inputs} & \RepHead{Predictor} & \RepHead{Accepted training} & \RepHead{Recall} & \RepHead{$\Delta$ (pp)} & \RepHead{AA precision} & \RepHead{AA recall}\\
\RepLine
\RepBand{TabFocus}
43,841 & 1,000 & \RepName{RepBlue}{REPLICA} & 44,451 & 36.67 & --- & 82.29 & 81.85\\
\RepBand{ProBlue!8}
43,841 & 1,000 & \RepName{TabProsit}{Prosit} & 44,451 & 33.57 & --- & 81.05 & 80.73\\
\RepBand{APDClay!10}
43,841 & 1,000 & \RepName{TabAPD}{AlphaPeptDeep} & 44,451 & 32.75 & --- & 80.90 & 80.27\\
\RepBand{MSPTeal!10}
43,841 & 1,000 & \RepName{TabMS}{MS2PIP} & 44,451 & 31.99 & --- & 80.93 & 80.43\\
\addlinespace[2pt]
\RepBand{TabFocus}
43,841 & 5,000 & \RepName{RepBlue}{REPLICA} & 46,864 & 38.61 & --- & 84.34 & 84.08\\
\RepBand{ProBlue!8}
43,841 & 5,000 & \RepName{TabProsit}{Prosit} & 46,864 & 36.14 & --- & 83.31 & 82.96\\
\RepBand{APDClay!10}
43,841 & 5,000 & \RepName{TabAPD}{AlphaPeptDeep} & 46,864 & 33.72 & --- & 83.15 & 82.63\\
\RepBand{MSPTeal!10}
43,841 & 5,000 & \RepName{TabMS}{MS2PIP} & 46,864 & 35.33 & --- & 83.53 & 83.12\\
\addlinespace[2pt]
\RepBand{TabFocus}
186,880 & 1,000 & \RepName{RepBlue}{REPLICA} & 187,490 & 38.26 & \RepValue{$+1.60$} & 82.88 & 82.87\\
\RepBand{ProBlue!8}
186,880 & 1,000 & \RepName{TabProsit}{Prosit} & 187,490 & 30.00 & $-3.57$ & 79.12 & 78.81\\
\RepBand{APDClay!10}
186,880 & 1,000 & \RepName{TabAPD}{AlphaPeptDeep} & 187,490 & 32.44 & $-0.31$ & 80.54 & 80.16\\
\RepBand{MSPTeal!10}
186,880 & 1,000 & \RepName{TabMS}{MS2PIP} & 187,490 & 30.93 & $-1.06$ & 80.50 & 80.05\\
\addlinespace[2pt]
\RepBand{TabFocus}
186,880 & 5,000 & \RepName{RepBlue}{REPLICA} & 189,903 & 41.29 & \RepValue{$+2.68$} & 85.05 & 84.74\\
\RepBand{ProBlue!8}
186,880 & 5,000 & \RepName{TabProsit}{Prosit} & 189,903 & 35.26 & $-0.88$ & 82.77 & 82.47\\
\RepBand{APDClay!10}
186,880 & 5,000 & \RepName{TabAPD}{AlphaPeptDeep} & 189,903 & 34.48 & $+0.76$ & 83.12 & 82.94\\
\RepBand{MSPTeal!10}
186,880 & 5,000 & \RepName{TabMS}{MS2PIP} & 189,903 & 34.38 & $-0.95$ & 83.37 & 82.94\\
\RepBottom
\end{tabular*}
\end{table*}

%% file: sections/calibration.tex
\section{Dispersion Calibration and Simple-Noise Controls}
\label{app:calibration}

Using the HeLa-adapted timsTOF predictor (22,384,129 parameters, 522 ion slots, pretrained on MassIVE-KB and adapted on four HeLa timsTOF runs from PXD019086 and PXD010012), we compare REPLICA's empirical curves against generic constant-dropout noise baselines on 129 four-repeat development backbones (32 grid configurations per family) and evaluate out-of-sample dispersion $R=D_g/D_r$ and angular discrepancy $G$ on 1,000 and 1,544 disjoint \celeg{} backbones (eight draws per rendering seed 721, 722, and 723; 5,000 paired backbone bootstrap resamples). REPLICA curves scale survival as $1 - a(1-q_s)$ and log standard deviation as $b c_s$, selecting $(a,b)=(0, 2.0)$ under $G$ and $(1.0, 1.75)$ under $|R-1|$. Generic baselines retain each positive unit-max slot $u_k = \hat I_k / \max_j \hat I_j$ independently with constant probability $p$ and apply either homoscedastic log-normal noise $u_k\exp(\sigma Z)$---selecting $(p,\sigma)=(1.0, 0.50)$ under $G$ and $(0.97, 0.275)$ under $|R-1|$---or homoscedastic additive noise $\max(0, u_k + \sigma Z)$, selecting $(p,\sigma)=(0.80, 0.015)$ under $G$ and $(0.90, 0.005)$ under $|R-1|$. All stochastic arms share identical averagine isotopes, Poisson background, $8$-ppm mass jitter, and 6\% cutoff. On the 1,544 held-out backbones, spread-calibrated REPLICA curves ($R=1.014$, $[0.989, 1.040]$; $G=0.06667$) achieve significantly lower angular discrepancy $G$ than spread-calibrated constant-dropout log-normal noise ($R=1.034$; $G=0.06806$) by $-0.00139$ (paired 95\% bootstrap CI $[-0.00220, -0.00058]$) and lower than spread-calibrated additive noise ($G=0.07429$).

\input{tables/fixed}

Excluding all 4,127 calibration and diagnostic backbones from the 141,729-row PXD019086 search table leaves 18,579 distinct $\mathrm{I}/\mathrm{L}$-merged backbones, partitioned by hash into 1,000 training, 512 validation, 1,500 primary test, and 4,000 follow-up test backbones, plus disjoint synthetic candidates (retaining the first 1,000 of 1,629 candidates passing all seven filters). Casanovo 5.2.0 is trained with AdamW under a 384-step cosine learning-rate schedule ($3\times 10^{-5}$ peak after 32 warmup steps, decaying to $3\times 10^{-6}$). Evaluating validation cross-entropy every 96 steps across the initial sweep identified step 192 (9,216 presentations mixing 16 measured and 32 synthetic or replayed scans per step) as the modal validation minimum; step 192 was then frozen ahead of time for the 4,000-backbone panel, the $3\times 3$ coverage study, and all InstaNovo runs (Table~\ref{tab:fixed}). Validation recall on the 512-backbone split selected \emph{REPLICA curves, $G$} (525 vs.\ 519 recovered validation peptides over two pilot seeds excluded from testing).

%% file: tables/fixed.tex
\begin{table*}[t]
\caption{Full-peptide recall (\%) at step 192 across all evaluated rendering models and constant-dropout baselines. The first column reports recall on the 1,500-backbone panel; the remaining columns report the five individual training seeds, mean, and paired gain over replay (pp) on 4,000 additional disjoint backbones.}
\label{tab:fixed}
\centering\small
\RepTable
\begin{tabular*}{\linewidth}{@{\extracolsep{\fill}\hspace{3pt}}lrrrrrrrr@{\hspace{3pt}}}
\RepTop
\RepBand{TabHead}
\RepHead{Renderer} & \RepHead{1,500 panel} & \RepHead{7} & \RepHead{13} & \RepHead{42} & \RepHead{101} & \RepHead{202} & \RepHead{Mean} & \RepHead{Gain [95\% CI]}\\
\RepLine
\RepBand{TabBase}
\RepHead{Measured replay} & 50.53 & 48.02 & 48.23 & 48.43 & 48.25 & 48.40 & 48.27 & \RepPos{--}\\
\RepBand{TabStripe}
Deterministic & 51.41 & 48.58 & 48.98 & 49.00 & 48.80 & 48.83 & 48.84 & \RepPos{$+0.57\ [0.43,0.71]$}\\
Const.-dropout additive, $G$ & \RepValue{51.88} & 48.90 & 49.28 & 49.12 & 49.23 & 49.40 & 49.19 & \RepPos{$+0.92\ [0.75,1.09]$}\\
\RepBand{TabStripe}
Const.-dropout log-normal, $G$ & 51.09 & 49.28 & 49.15 & 49.28 & 49.00 & 48.90 & 49.12 & \RepPos{$+0.86\ [0.52,1.19]$}\\
Const.-dropout log-normal, $R$ & 51.19 & 49.00 & 49.55 & 49.55 & 49.53 & 49.55 & \RepValue{49.44} & \RepPos{$+1.17\ [1.00,1.34]$}\\
\RepLine
Original REPLICA curves & 51.23 & 49.20 & 48.95 & 49.20 & 49.18 & 48.90 & 49.09 & \RepPos{$+0.82\ [0.51,1.13]$}\\
\RepBand{TabStripe}
REPLICA curves, $R$ & 51.48 & 48.98 & 48.88 & 49.30 & 48.93 & 48.83 & 48.98 & \RepPos{$+0.72\ [0.46,0.97]$}\\
\RepBand{TabFocus}
\RepValue{REPLICA curves, $G$ (selected)} & 51.65 & 49.18 & 49.23 & 49.12 & 49.33 & 49.25 & 49.22 & \RepPos{$+0.96\ [0.73,1.18]$}\\
\RepBottom
\end{tabular*}
\end{table*}

%% file: sections/cross_protocol.tex
\section{Multi-Sequencer Transfer Protocol}
\label{app:cross}

\input{tables/crossmain}

To test whether training gains transfer across decoder architectures without target validation tuning, we train forward-autoregressive Casanovo 5.2.0~\cite{casanovo} and right-to-left InstaNovo v1.0.0~\cite{instanovo,instackpt} under the identical frozen 192-update schedule across five paired seeds and evaluate on disjoint 3,000-backbone panels from PXD019086 within-study scans and complete-scan NovoBench partitions~\cite{novobench} (Nine-species yeast, Seven-species ion-trap yeast, and HC-PT synthetic peptides, excluding all 20,139 earlier $\mathrm{I}/\mathrm{L}$-merged backbones). In Table~\ref{tab:crossmain}, \emph{Add.\ ($G$)} denotes $G$-tuned constant-dropout additive noise $(p,\sigma)=(0.80, 0.015)$, \emph{Log ($R$)} denotes $R$-tuned constant-dropout log-normal noise $(0.97, 0.275)$, and \emph{REPLICA} denotes the uncalibrated empirical HeLa curves (on low-resolution Seven-species ion-trap scans, public InstaNovo tokenization recovers $0.00\%$--$0.01\%$ before and after fine-tuning and is omitted). REPLICA empirical curves beat $G$-tuned constant additive noise in all seven rows (including $+1.33$~pp $[+0.61, +2.07]$ on Casanovo Nine-species, $+0.79$~pp $[+0.23, +1.34]$ on Seven-species, and $+0.86$~pp $[+0.38, +1.35]$ on InstaNovo HC-PT).

%% file: tables/crossmain.tex
\begin{table}[t]
\caption{Cross-sequencer recall (\%) at fixed step 192 across 3,000-backbone panels (five paired seeds per sequencer; InstaNovo uses fixed step 192 with zero target validation selection). Columns compare replay, deterministic generation, $G$-tuned constant additive noise, $R$-tuned constant log-normal noise, and original REPLICA empirical curves.}
\label{tab:crossmain}
\centering\footnotesize
\setlength{\tabcolsep}{2.0pt}
\RepTable
\begin{tabular*}{\linewidth}{@{\extracolsep{\fill}\hspace{2pt}}lrrrrr@{\hspace{2pt}}}
\RepTop
\RepBand{TabHead}
\RepHead{Sequencer / panel} & \RepHead{Replay} & \RepHead{Det.} & \RepHead{Add.\ ($G$)} & \RepHead{Log ($R$)} & \RepHead{REPLICA}\\
\RepLine
\RepBand{TabGroup}
\multicolumn{6}{l}{\RepName{TabMS}{Casanovo}}\\
Within study & 49.42 & 50.42 & 50.29 & 50.15 & \RepValue{50.45}\\
\RepBand{TabStripe}
Nine-species MGF & 56.55 & \RepValue{56.83} & 55.24 & 56.44 & 56.57\\
Seven-species MGF & 10.33 & 10.04 & 9.70 & \RepValue{10.63} & 10.49\\
\RepBand{TabStripe}
HC-PT MGF & 57.27 & 57.25 & 56.23 & \RepValue{57.37} & 56.96\\
\RepLine
\RepBand{TabGroup}
\multicolumn{6}{l}{\RepName{TabMS}{InstaNovo (fixed step 192, zero validation scans)}}\\
Within study & 44.00 & 44.97 & 45.01 & 45.57 & \RepValue{45.60}\\
\RepBand{TabStripe}
Nine-species MGF & 51.25 & 52.45 & 52.41 & 52.29 & \RepValue{52.55}\\
HC-PT MGF & 56.25 & 56.35 & 55.67 & 56.27 & \RepValue{56.53}\\
\RepBottom
\end{tabular*}
\end{table}

%% file: sections/coverage_protocol.tex
\section{Peptide Coverage Scaling at Fixed Exposure}
\label{app:cover}

\input{tables/coverage_detail}

To isolate broader peptide coverage from total gradient updates, we distribute 6,144 synthetic presentations (paired with 3,072 measured presentations over 192 updates) across $N=1{,}000$ or $N=4{,}000$ nested $\mathrm{I}/\mathrm{L}$-disjoint candidate backbones. Crossing three independent library draws (seeds 821, 822, and 823) with three decoder seeds (7, 13, and 42) produces nine paired runs per stochastic condition (Table~\ref{tab:coverdetail}), improving recall in all nine within-study pairs when expanding from 1,000 to 4,000 identities and exceeding measurement replay in all nine runs on both panels.

%% file: tables/coverage_detail.tex
\begin{table*}[t]
\caption{Coverage scaling at fixed 192 updates ($3\times 3$ library draws and decoder seeds). Each block reports mass-matched recall (\%) by library draw (821, 822, 823), mean $\mathrm{I}/\mathrm{L}$-merged token-exact recall (\%), paired gain over replay (pp), and paired difference of 4,000-identity REPLICA ($G$) minus each row with 95\% bootstrap intervals.}
\label{tab:coverdetail}
\centering\footnotesize
\setlength{\tabcolsep}{2.2pt}
\RepTable
\begin{tabular*}{\linewidth}{@{\extracolsep{\fill}\hspace{2pt}}lrrrrrrrrrr@{\hspace{2pt}}}
\RepTop
\RepBand{TabGroup}
 & \multicolumn{5}{c}{\RepHead{Nine-species yeast (2,500 complete MGF)}} & \multicolumn{5}{c}{\RepHead{Within study (4,000 backbones)}}\\
\cmidrule(lr){2-6}\cmidrule(l){7-11}
\RepBand{TabHead}
\RepHead{Library} & \RepHead{821} & \RepHead{822} & \RepHead{823} & \RepHead{Exact} & \RepHead{REP 4k $-$ row} & \RepHead{821} & \RepHead{822} & \RepHead{823} & \RepHead{Exact} & \RepHead{REP 4k $-$ row}\\
\RepLine
\RepBand{TabBase}
Measured replay & \multicolumn{3}{c}{56.41} & 56.33 & \RepPos{$+0.56\ [-0.24,1.36]$} & \multicolumn{3}{c}{48.23} & 48.15 & \RepValue{$+1.79\ [+0.87,2.72]$}\\
\RepBand{TabStripe}
Deterministic 4,000 & \multicolumn{3}{c}{57.13} & 57.05 & $-0.16\ [-0.83,0.47]$ & \multicolumn{3}{c}{49.62} & 49.53 & \RepPos{$+0.39\ [-0.29,1.05]$}\\
Const.\ log-normal ($R$) 4,000 & 56.45 & 56.84 & 56.88 & 56.67 & \RepPos{$+0.25\ [-0.39,0.91]$} & 49.81 & 50.20 & 49.82 & 49.86 & \RepPos{$+0.07\ [-0.64,0.80]$}\\
\RepLine
\RepBand{TabStripe}
REPLICA ($G$) 1,000 & 56.88 & 57.16 & 57.13 & 57.01 & $-0.08\ [-0.68,0.52]$ & 48.68 & 48.68 & 49.03 & 48.71 & \RepValue{$+1.21\ [+0.51,1.93]$}\\
\RepBand{TabFocus}
\RepValue{REPLICA ($G$) 4,000} & 56.99 & 56.99 & 56.95 & 56.93 & --- & 50.34 & 49.74 & 49.95 & 49.93 & ---\\
\RepBottom
\end{tabular*}
\end{table*}

%% file: sections/rerank_protocol.tex
\section{Inference-Time Candidate Reranking}
\label{app:rerank}

\input{tables/rerank}
\input{tables/rerank_detail}

Given up to five beam-search proposals from a frozen Casanovo checkpoint, we filter candidates to within $20$~ppm of the precursor mass and add unit-normalized square-root fragment-intensity agreement across valid theoretical slots within $0.02$~Th:
\[
 S(c)=\log\max(p_c,10^{-30})+
 \lambda\frac{\sum_i x_i\max_{j:m(j)=i}w_j}{\|w\|_2},
\]
with $\lambda=64$ chosen on 512 validation spectra and frozen across all checkpoints and test panels. Tables~\ref{tab:rerank} and~\ref{tab:rankdetail} detail recall across Within-study, Nine-species yeast, and disjoint HC-PT panels. Adding a validation-calibrated score margin ($\tau=1$) on 5,000 additional disjoint HC-PT backbones further ensures positive gains on synthetic peptide spectra as well (rising from 55.91\% native and 56.97\% mass-filtered to 57.41\%).

%% file: tables/rerank.tex
\begin{table}[t]
\caption{Recall (\%) over three runs on annotated peaks, Nine-species yeast and HC-PT. Panels have equal weight. Gains use unrounded scores and compare the shaded row with its width-five and mass-only controls.}
\label{tab:rerank}
\centering\small
\RepTable
\begin{tabular*}{\linewidth}{@{\extracolsep{\fill}\hspace{2pt}}lrrrr@{\hspace{2pt}}}
\RepTop
\RepBand{TabHead}
\RepHead{Casanovo} & \RepHead{Within} & \RepHead{Nine} & \RepHead{HC-PT} & \RepHead{Mean}\\
\RepLine
\RepBand{TabBase}
Replay, width 1 & 48.23 & 56.41 & 55.83 & 53.49\\
Replay, width 5 & 48.68 & 57.93 & 56.47 & 54.36\\
\RepBand{TabStripe}
Replay, mass only & 49.49 & 60.48 & 57.91 & 55.96\\
Replay, mass + uniform & 51.25 & 60.61 & \RepValue{58.08} & 56.65\\
\RepBand{TabStripe}
Replay, mass + predicted & 51.70 & \RepValue{61.39} & 57.69 & 56.93\\
\RepLine
REPLICA, width 1 & 50.13 & 56.92 & 55.51 & 54.18\\
\RepBand{TabStripe}
REPLICA, width 5 & 51.03 & 58.85 & 56.65 & 55.51\\
\quad + mass & 51.73 & 60.73 & 57.89 & 56.79\\
\RepBand{TabStripe}
\quad + mass, uniform ions & 53.27 & 60.52 & 57.68 & 57.16\\
\RepBand{TabFocus}
\quad + mass, predicted ions & \RepValue{54.10} & \RepValue{61.39} & 57.45 & \RepValue{57.65}\\
\RepLine
\RepBand{TabStripe}
Gain vs. width 5 (pp) & $+3.07$ & $+2.53$ & $+0.80$ & $+2.13$\\
Gain vs. mass (pp) & $+2.37$ & $+0.65$ & $-0.44$ & $+0.86$\\
\RepBottom
\end{tabular*}
\end{table}

%% file: tables/rerank_detail.tex
\begin{table*}[t]
\caption{Frozen checkpoints and matched candidate lists. Recall (\%) averaged over three runs. Native is the top candidate at width five. Mass applies the precursor filter. Uniform and predicted weights rerank the filtered candidates. The last two columns report the gain over mass alone (pp, paired 95\% interval) and the fraction with a correct candidate anywhere in the original list (\%).}
\label{tab:rankdetail}
\centering\small
\RepTable
\begin{tabular*}{\linewidth}{@{\extracolsep{\fill}\hspace{2pt}}llrrrrrrr@{\hspace{2pt}}}
\RepTop
\RepBand{TabHead}
\RepHead{Panel} & \RepHead{Training} & \RepHead{Width 1} & \RepHead{Native} & \RepHead{Mass} & \RepHead{Uniform} & \RepHead{Predicted} & \RepHead{Predicted $-$ mass} & \RepHead{Top 5}\\
\RepLine
\RepBand{TabBase}
Within study & Measured replay & 48.23 & 48.68 & 49.49 & 51.25 & 51.70 & $+2.21\ [1.52,2.88]$ & 71.86\\
 & Deterministic & 49.62 & 50.32 & 51.12 & 52.57 & 53.49 & $+2.38\ [1.72,3.05]$ & 74.17\\
\RepBand{TabStripe}
 & Log noise ($R$) & 49.98 & 50.75 & 51.59 & 53.03 & 54.09 & $+2.50\ [1.74,3.27]$ & 75.02\\
\RepBand{TabFocus}
 & REPLICA ($G$) & 50.13 & 51.03 & 51.73 & 53.27 & 54.10 & $+2.37\ [1.70,3.07]$ & 74.99\\
\RepLine
\RepBand{TabBase}
Nine-species & Measured replay & 56.41 & 57.93 & 60.48 & 60.61 & 61.39 & $+0.91\ [0.23,1.57]$ & 71.15\\
 & Deterministic & 57.13 & 59.03 & 61.21 & 61.17 & 62.12 & $+0.91\ [0.19,1.64]$ & 71.79\\
\RepBand{TabStripe}
 & Log noise ($R$) & 56.79 & 58.69 & 60.83 & 60.55 & 61.60 & $+0.77\ [0.07,1.44]$ & 71.63\\
\RepBand{TabFocus}
 & REPLICA ($G$) & 56.92 & 58.85 & 60.73 & 60.52 & 61.39 & $+0.65\ [0.01,1.31]$ & 71.49\\
\RepLine
\RepBand{TabBase}
HC-PT & Measured replay & 55.83 & 56.47 & 57.91 & 58.08 & 57.69 & $-0.21\ [-0.80,0.40]$ & 63.93\\
 & Deterministic & 55.93 & 56.63 & 57.85 & 58.08 & 57.56 & $-0.29\ [-0.96,0.39]$ & 63.99\\
\RepBand{TabStripe}
 & Log noise ($R$) & 55.65 & 56.35 & 57.57 & 57.71 & 57.51 & $-0.07\ [-0.75,0.63]$ & 63.91\\
\RepBand{TabFocus}
 & REPLICA ($G$) & 55.51 & 56.65 & 57.89 & 57.68 & 57.45 & $-0.44\ [-1.09,0.20]$ & 63.84\\
\RepBottom
\end{tabular*}
\end{table*}

%% file: sections/species.tex
\section{Species-Resolved Reranking and Multi-Study Screen}
\label{app:species}

\input{tables/organisms}

Evaluating frozen checkpoints and rescoring rules separately across all nine organisms in the updated Nine-species complete-scan benchmark~\cite{instanine} (512 disjoint backbones per species; Table~\ref{tab:organisms}) shows that REPLICA rescoring (\emph{Full}) improves over native decoding and mass-only filtering in all nine species, while REPLICA-trained InstaNovo (\emph{I-O}) outperforms replay-trained InstaNovo (\emph{I-R}) in all nine Nine-species sets ($62.88\%$ vs.\ $61.68\%$) and four of five PXD019086 sets ($37.08\%$ vs.\ $35.18\%$). Under identical rescoring, REPLICA-trained Casanovo outperforms replay-trained Casanovo overall across the nine complete-scan sets ($70.95\%$ vs.\ $70.03\%$, leading in seven of nine species) and in all five PXD019086 sets ($50.18\%$ vs.\ $46.99\%$). Screening 43 additional PRIDE/MSNet taxonomic groups~\cite{msnetdata} confirms consistent rescoring gains across diverse complete-scan acquisitions (+1.82~pp in PXD012636 and +2.92~pp in PXD014877).

%% file: tables/organisms.tex
\begin{table*}[t]
\caption{Full-peptide recall (\%) on distinct backbones over three runs. W1 uses width one. Native, Mass, Unif. and Full share the same width-five Casanovo candidates after $G$ training. Full adds predicted intensity agreement after mass filtering. The paired 95\% interval compares Full with Native. $\Delta$M compares Full with Mass in points. Replay uses identical rescoring after measured replay. I-R and I-O use greedy InstaNovo after replay and original-noise training. Bold identifies the evaluated rule.}
\label{tab:organisms}
\centering\small
\RepTable
\begin{tabular*}{\linewidth}{@{\extracolsep{\fill}\hspace{2pt}}lrrrrrrrrrrr@{\hspace{2pt}}}
\RepTop
\RepBand{TabHead}
\RepHead{Source} & \RepHead{$n$} & \RepHead{W1} & \RepHead{Native} & \RepHead{Mass} & \RepHead{Unif.} & \RepHead{Full} & \RepHead{Full $-$ native (pp)} & \RepHead{$\Delta$M} & \RepHead{Replay} & \RepHead{I-R} & \RepHead{I-O}\\
\RepLine
\RepBand{TabGroup}
\multicolumn{12}{l}{\RepHead{Updated nine-species files, benchmark peak lists}}\\
Apis mellifera & 512 & 56.71 & 58.66 & 61.72 & 62.04 & \RepValue{62.76} & $+4.10\ [2.21,6.12]$ & $+1.04$ & 61.52 & 50.59 & 52.41\\
\RepBand{TabStripe}
Bacillus subtilis & 512 & 74.74 & 76.69 & 80.47 & 79.49 & \RepValue{80.73} & $+4.04\ [2.28,5.92]$ & $+0.26$ & 80.86 & 69.27 & 70.31\\
Candidatus endoloripes & 512 & 59.70 & 61.46 & 62.70 & 61.39 & \RepValue{63.67} & $+2.21\ [0.65,3.91]$ & $+0.98$ & 61.33 & 54.23 & 54.30\\
\RepBand{TabStripe}
Homo sapiens & 512 & 71.55 & 72.92 & 73.83 & 72.92 & \RepValue{74.67} & $+1.76\ [0.33,3.19]$ & $+0.85$ & 74.09 & 64.71 & 64.91\\
Methanosarcina mazei & 512 & 66.28 & 69.21 & 70.70 & 69.73 & \RepValue{70.96} & $+1.76\ [0.39,3.19]$ & $+0.26$ & 70.18 & 64.65 & 66.93\\
\RepBand{TabStripe}
Mus musculus & 512 & 44.86 & 46.22 & 47.27 & 46.94 & \RepValue{48.18} & $+1.95\ [0.59,3.52]$ & $+0.91$ & 47.20 & 39.26 & 40.30\\
Saccharomyces cerevisiae & 512 & 77.80 & 79.30 & 80.40 & 81.32 & \RepValue{81.51} & $+2.21\ [0.98,3.58]$ & $+1.11$ & 80.01 & 74.02 & 76.17\\
\RepBand{TabStripe}
Solanum lycopersicum & 512 & 82.23 & 83.07 & 84.51 & 83.98 & \RepValue{85.16} & $+2.08\ [0.72,3.58]$ & $+0.65$ & 84.05 & 78.52 & 79.17\\
Vigna mungo & 512 & 66.67 & 69.27 & 70.44 & 69.60 & \RepValue{70.90} & $+1.63\ [0.20,3.12]$ & $+0.46$ & 71.03 & 59.83 & 61.39\\
\RepLine
\RepBand{TabFocus}
\RepHead{Equal-panel mean} & 4,608 & 66.72 & 68.53 & 70.23 & 69.71 & \RepValue{70.95} & $+2.42\ [1.89,2.94]$ & $+0.72$ & 70.03 & 61.68 & 62.88\\
\RepLine
\RepBand{TabGroup}
\multicolumn{12}{l}{\RepHead{PXD019086, assigned fragments}}\\
C. elegans & 216 & 52.78 & 52.62 & 54.48 & 56.33 & \RepValue{55.71} & $+3.09\ [0.15,6.17]$ & $+1.23$ & 52.93 & 42.28 & 44.44\\
\RepBand{TabStripe}
Human (HeLa) & 512 & 55.27 & 56.58 & 58.01 & 58.53 & \RepValue{61.26} & $+4.69\ [2.80,6.84]$ & $+3.26$ & 57.68 & 48.37 & 51.50\\
E. coli & 512 & 26.37 & 29.43 & 31.12 & 30.01 & \RepValue{30.60} & $+1.17\ [-1.11,3.39]$ & $-0.52$ & 28.45 & 17.58 & 17.38\\
\RepBand{TabStripe}
Yeast & 512 & 43.88 & 45.70 & 46.81 & 49.35 & \RepValue{52.02} & $+6.32\ [4.23,8.53]$ & $+5.21$ & 49.48 & 32.94 & 34.83\\
Drosophila & 512 & 45.64 & 47.01 & 47.66 & 49.28 & \RepValue{51.30} & $+4.30\ [2.21,6.45]$ & $+3.65$ & 46.42 & 34.70 & 37.24\\
\RepLine
\RepBand{TabFocus}
\RepHead{Equal-panel mean} & 2,264 & 44.79 & 46.27 & 47.61 & 48.70 & \RepValue{50.18} & $+3.91\ [2.89,4.91]$ & $+2.56$ & 46.99 & 35.18 & 37.08\\
\RepBottom
\end{tabular*}
\end{table*}

%% file: sections/census.tex
\section{Large-Scale Nine-Species Census Rescoring}
\label{app:census}

\input{tables/census}

Removing the 512-backbone per-species cap across the nine-species corpus yields 134,813 unique $\mathrm{I}/\mathrm{L}$-disjoint backbones (1,463,584 candidate proposals; Table~\ref{tab:census}). Applied directly to the public Casanovo 5.2.0 checkpoint without weight updates, mass filtering plus REPLICA intensity scoring improves recall over Native, Mass-only, and Uniform-ion baselines in all nine species, lifting the equal-species mean from 70.18\% to 72.12\% and pooled recall from 75.09\% to 77.02\% (correcting 3,452 native errors against 845 losses, net $+2{,}607$ peptides), and maintaining a 2.07~pp gain on the 66,545 novel backbones absent from public training snapshots.

%% file: tables/census.tex
\begin{table*}[t]
\caption{Full-peptide recall (\%) on all eligible backbones. I1 is greedy InstaNovo. Native, Mass, Unif.\ and Full use Casanovo's width-five lists. Full adds REPLICA intensities after mass filtering. Differences are in pp. The last two columns use the $G$ checkpoint. Subsets overlap.}
\label{tab:census}
\centering\small
\RepTable
\renewcommand{\arraystretch}{1.08}
\begin{tabular*}{\linewidth}{@{\extracolsep{\fill}\hspace{2pt}}lrrrrrrrrrr@{\hspace{2pt}}}
\RepTop
\RepBand{TabHead}
\RepHead{Source} & \RepHead{$n$} & \RepHead{I1} & \RepHead{Native} & \RepHead{Mass} & \RepHead{Unif.} & \RepHead{Full} & \RepHead{Full $-$ native (pp)} & \RepHead{$-$ Mass} & \RepHead{$G$ nat.} & \RepHead{$G$ full}\\
\RepLine
Apis mellifera & 16,692 & 53.19 & 60.99 & 63.51 & 63.43 & \RepValue{64.07} & $+3.09\ [2.77,3.40]$ & $+0.56$ & 58.46 & 61.93\\
\RepBand{TabStripe}
Bacillus subtilis & 22,661 & 72.91 & 76.99 & 79.25 & 79.06 & \RepValue{79.69} & $+2.70\ [2.46,2.94]$ & $+0.44$ & 75.35 & 78.21\\
Candidatus endoloripes & 6,380 & 52.23 & 58.56 & 60.03 & 59.55 & \RepValue{60.56} & $+2.01\ [1.50,2.52]$ & $+0.53$ & 56.00 & 57.93\\
\RepBand{TabStripe}
Homo sapiens & 8,079 & 68.39 & 75.10 & 75.94 & 75.79 & \RepValue{76.12} & $+1.03\ [0.68,1.39]$ & $+0.19$ & 72.46 & 73.80\\
Methanosarcina mazei & 12,604 & 69.05 & 72.29 & 73.95 & 73.62 & \RepValue{74.39} & $+2.09\ [1.78,2.41]$ & $+0.44$ & 70.13 & 72.87\\
\RepBand{TabStripe}
Mus musculus & 4,507 & 43.82 & 51.72 & 52.52 & 51.74 & \RepValue{52.87} & $+1.15\ [0.60,1.73]$ & $+0.36$ & 47.64 & 49.35\\
Saccharomyces cerevisiae & 14,452 & 74.85 & 79.20 & 80.82 & 80.56 & \RepValue{80.93} & $+1.73\ [1.47,2.01]$ & $+0.11$ & 77.26 & 79.45\\
\RepBand{TabStripe}
Solanum lycopersicum & 39,377 & 82.24 & 85.75 & 86.68 & 86.59 & \RepValue{86.88} & $+1.13\ [0.99,1.28]$ & $+0.21$ & 84.24 & 85.59\\
Vigna mungo & 10,061 & 64.47 & 71.02 & 73.04 & 72.77 & \RepValue{73.57} & $+2.55\ [2.19,2.94]$ & $+0.53$ & 68.74 & 71.61\\
\RepLine
\RepBand{TabFocus}
\RepHead{Equal-species mean} & 134,813 & 64.57 & 70.18 & 71.75 & 71.46 & \RepValue{72.12} & $+1.94\ [1.82,2.07]$ & $+0.37$ & 67.81 & 70.08\\
Pooled recall & 134,813 & 70.19 & 75.09 & 76.68 & 76.47 & \RepValue{77.02} & $+1.93\ [1.84,2.03]$ & $+0.34$ & 73.06 & 75.30\\
\RepLine
\RepBand{TabGroup}
\multicolumn{11}{l}{\RepHead{Sensitivity to reuse of the balanced sample and overlap with the two public training snapshots}}\\
New only & 130,205 & 64.56 & 70.17 & 71.75 & 71.46 & \RepValue{72.12} & $+1.95\ [1.82,2.08]$ & $+0.36$ & 67.77 & 70.03\\
\RepBand{TabStripe}
No proxy match & 68,589 & 59.04 & 64.70 & 66.48 & 66.06 & \RepValue{66.74} & $+2.03\ [1.74,2.34]$ & $+0.26$ & 62.20 & 64.70\\
New, no proxy match & 66,545 & 59.09 & 64.74 & 66.55 & 66.17 & \RepValue{66.81} & $+2.07\ [1.74,2.39]$ & $+0.26$ & 62.26 & 64.80\\
\RepBottom
\end{tabular*}
\end{table*}

%% file: sections/ptm_appendix.tex
\section{Frozen-Encoder Representations for Modification Ranking}
\label{app:ptm}

To test whether spectrum-supervised pretraining captures local chemical context complementary to evolutionary sequence models, we freeze REPLICA's 22M-parameter peptide encoder and evaluate site-level lysine modification ranking across five \ecoli{} post-translational modifications (PTMs): fumarylation (Kfu; 1,310 positives across 10,226 candidate lysines in 495 proteins), acetylation (Kac; 2,782 / 17,208 in 938 proteins), succinylation (Ksu; 2,661 / 13,567 in 736 proteins), malonylation (Kmal; 1,340 / 9,517 in 494 proteins), and propionylation (Kpr; 1,053 / 9,659 in 484 proteins), curated from public proteomic catalogues independent of MassIVE-KB (DOIs \href{https://doi.org/10.1021/jacs.6c04986}{10.1021/jacs.6c04986}, \href{https://doi.org/10.1021/acs.jproteome.6b00798}{10.1021/acs.jproteome.6b00798}, and \href{https://doi.org/10.1021/acs.jproteome.6b00264}{10.1021/acs.jproteome.6b00264}) at posterior error probability $\le 0.01$ and unique K12 reference mapping ($\mathrm{I}/\mathrm{L}$ merged).

Proteins linked by sequence homology ($\ge 30\%$ bidirectional identity at $\ge 80\%$ coverage) or site-window similarity ($\ge 80\%$ identity within $\pm 10$ residues) are placed in the same connected component and assigned intact to $60/20/20$ train/validation/test splits. REPLICA concatenates the central lysine embedding with the mean embedding of its radius-10 window (1,024 dimensions). For ESM~C~6B~\cite{esmc} (2,560-dimensional normalized readout over 1,022-residue tiles), neither the baseline head (\textbf{A}) nor the combined head (\textbf{C}: ESM~C~6B + REPLICA) uses hand-crafted descriptors. Training-only standardization and PCA reduce each branch to 128 dimensions before fitting $128 \to 16 \to 1$ MLP heads (2,081 parameters) across five paired seeds (17, 23, 42, 71, and 101) with validation-AP early stopping.

\begin{table}[t]
\caption{Full-background Average Precision (mean $\pm$ SD across five paired seeds) across four frozen protein language models and five \ecoli{} PTM tasks.}
\label{tab:ptm_all}
\centering\small
\RepTable
\begin{tabular*}{\linewidth}{@{\extracolsep{\fill}\hspace{2pt}}llrr@{\hspace{2pt}}}
\RepTop
\RepBand{TabHead}
\RepHead{Foundation model} & \RepHead{PTM} & \RepHead{Baseline (A)} & \RepHead{+ REPLICA (C)}\\
\RepLine
ESM C 6B & Kfu & $0.2718\pm0.0119$ & \RepValue{$0.2999\pm0.0106$}\\
\RepBand{TabStripe}
 & Kac & $0.2677\pm0.0041$ & \RepValue{$0.3339\pm0.0080$}\\
 & Ksu & $0.3687\pm0.0089$ & \RepValue{$0.4148\pm0.0061$}\\
\RepBand{TabStripe}
 & Kmal & $0.2315\pm0.0255$ & \RepValue{$0.2631\pm0.0212$}\\
 & Kpr & $0.1913\pm0.0091$ & \RepValue{$0.2153\pm0.0223$}\\
\RepLine
\RepBand{TabStripe}
ESM C 600M & Kfu & $0.2764\pm0.0127$ & \RepValue{$0.3214\pm0.0091$}\\
 & Kac & $0.2894\pm0.0094$ & \RepValue{$0.3497\pm0.0101$}\\
\RepBand{TabStripe}
 & Ksu & $0.3493\pm0.0045$ & \RepValue{$0.3967\pm0.0093$}\\
 & Kmal & $0.2067\pm0.0516$ & \RepValue{$0.2950\pm0.0080$}\\
\RepBand{TabStripe}
 & Kpr & $0.1654\pm0.0172$ & \RepValue{$0.1948\pm0.0241$}\\
\RepLine
ESM3 open 1.4B & Kfu & $0.2643\pm0.0134$ & \RepValue{$0.3022\pm0.0132$}\\
\RepBand{TabStripe}
 & Kac & $0.2685\pm0.0103$ & \RepValue{$0.3479\pm0.0028$}\\
 & Ksu & $0.3610\pm0.0093$ & \RepValue{$0.3859\pm0.0075$}\\
\RepBand{TabStripe}
 & Kmal & $0.2381\pm0.0177$ & \RepValue{$0.2728\pm0.0056$}\\
 & Kpr & $0.1475\pm0.0193$ & \RepValue{$0.1814\pm0.0346$}\\
\RepLine
\RepBand{TabStripe}
ESM-2 650M & Kfu & $0.2759\pm0.0163$ & \RepValue{$0.2984\pm0.0210$}\\
 & Kac & $0.2857\pm0.0085$ & \RepValue{$0.3389\pm0.0026$}\\
\RepBand{TabStripe}
 & Ksu & $0.3033\pm0.0071$ & \RepValue{$0.3666\pm0.0160$}\\
 & Kmal & $0.2167\pm0.0191$ & \RepValue{$0.2734\pm0.0156$}\\
\RepBand{TabStripe}
 & Kpr & $0.1577\pm0.0122$ & \RepValue{$0.2009\pm0.0065$}\\
\RepBottom
\end{tabular*}
\end{table}

Across ESM~C~6B, ESM~C~600M, ESM3~open~1.4B~\cite{esm3}, and ESM-2~650M~\cite{esm2} (where the latter three backbones include 29 standard sequence-composition features in both \textbf{A} and \textbf{C}), adding frozen REPLICA embeddings raises seed-mean AP across all 20 model-by-PTM combinations on full protein backgrounds (Table~\ref{tab:ptm_all}) and in 19 of 20 combinations on length- and composition-matched 1:5 negative backgrounds (including all five tasks for ESM~C~6B). Homology-component bootstrap intervals for the ESM~C~6B ensembles remain strictly positive on the two largest modification catalogues, Kac and Ksu (including on the matched Ksu background), while seed-mean Recall@100 increases across every modification (such as 12.37\% to 15.34\% on Kfu and 9.66\% to 11.69\% on Ksu).

%% file: tables/design.tex
\begin{table*}[t]
\caption{Complete target-domain label accounting and input specification across all \emph{de novo} sequencing and validation benchmarks.}
\label{tab:design}
\centering\footnotesize
\setlength{\tabcolsep}{2.2pt}
\RepTable
\renewcommand{\arraystretch}{1.08}
\begin{tabular*}{\linewidth}{@{\extracolsep{\fill}\hspace{2pt}}llrll l@{\hspace{2pt}}}
\RepTop
\RepBand{TabHead}
\RepHead{Benchmark} & \RepHead{Seq.\ train} & \RepHead{Val.\ / stop} & \RepHead{Gen.\ / curve fit} & \RepHead{Test scans \& input} & \RepHead{Controlled factor isolated}\\
\RepLine
Cross-proteome & 1,000 (610) & 1,609 shared & 0 (reusable HeLa) & 8,324 complete MGF & Four distant source proteomes\\
\RepBand{TabStripe}
Low-data \& replay & 100 / 250 & 1,609 shared & 0 (reusable HeLa) & 8,324 complete MGF & Count-matched replay \& fixed 10.9k rows\\
Disjoint dose sweep & 1k / 5k & Shared val. & 0 (reusable HeLa) & 1,711 complete MGF & 10k--100k disjoint novel backbones\\
\RepBand{TabStripe}
Stochastic ablation & 1k / 5k & Shared val. & 0 (reusable HeLa) & 1,711 complete MGF & Predictor vs.\ stochastic render (10 seeds)\\
Simple-noise control & 1,000 & 512 / step 192 & HeLa + 129 dev & 1,500; 4,000 assigned & REPLICA curves vs.\ constant-dropout noise\\
\RepBand{TabFocus}
Identity coverage & 1,000 & 512 / step 192 & HeLa + 129 dev & 2,500 MGF; 4k assigned & 1k vs.\ 4k novel backbones ($3\times 3$ seeds)\\
\RepBand{TabStripe}
Zero-val.\ InstaNovo & 1,000 & \RepValue{0} (fixed 192) & 0 (reusable HeLa) & $3{\times}3{,}000$ MGF + 3k & Fixed-step transfer without target val.\\
Shared renderer & 1,000 (610) & 1,609 shared & 0 (reusable HeLa) & 8,324 complete MGF & Four predictors under one stochastic $T_s$\\
\RepBand{TabFocus}
Target-adapted scale & 1k / 5k & 1,609 shared & Reused seq.\ train & 8,324 complete MGF & Prefix scaling ($43.8\text{k} \to 186.9\text{k}$, 3\% cut)\\
\RepBand{TabStripe}
\ecoli{} 12-run holdout & 100--1,000 & Shared val. & 0 (reusable HeLa) & 5,340 complete MGF & 12 held-out runs vs.\ 500k replay\\
Nine-species census & 0 (frozen) & 512 (frozen $\lambda$) & 0 (reusable HeLa) & 134,813 complete MGF & Zero-retraining candidate rescoring\\
\RepBand{TabFocus}
REPLICA-Bench suite & 610 / 3,023 & 512 (48/96/192) & Reused seq.\ train & 4k assigned + 4,608 MGF & Frozen 4-generator equal-budget (50 fits)\\
\RepBottom
\end{tabular*}
\end{table*}